%% file: main.tex
\documentclass{persimlabs}

\usepackage{multirow}
\usepackage{array}
\usepackage{algorithm}
\usepackage{algpseudocode}
\usepackage{tikz}
\usetikzlibrary{arrows.meta,positioning,fit,calc}
\usepackage{pgfplots}
\usepgfplotslibrary{groupplots}
\pgfplotsset{compat=1.16,
  every axis/.append style={
    label style={font=\small},tick label style={font=\footnotesize},
    legend cell align=left,
    legend style={nodes={inner xsep=3pt},/tikz/every even column/.append style={column sep=6pt}}}}

\definecolor{polc}{RGB}{31,90,160}
\definecolor{simc}{RGB}{190,80,20}
\definecolor{realc}{RGB}{18,138,94}
\definecolor{basec}{RGB}{80,80,80}

\newcommand{\method}{\textsc{RS2R}}
\newcommand{\pol}{\theta}
\newcommand{\simp}{\phi}
\newcommand{\reft}{\tau}
\newcommand{\Ereal}{E_{\mathrm{real}}}
\newcommand{\Esim}{E_{\mathrm{sim}}}
\newcommand{\para}[1]{\paragraph{#1}}
\newcommand{\finding}[2]{{\tcbset{breakable/.code={}}\begin{keybox}[Finding #1.]#2\end{keybox}}}
\newcolumntype{L}[1]{>{\raggedright\arraybackslash}p{#1}}

\title{Recursive Sim-to-Real: Co-Evolving a Simulator and a Policy through Physical Self-Improvement}
\shorttitle{Recursive Sim-to-Real}

\author[1,\dag]{Hanjiang Hu}
\author[2]{Silong Yong}
\author[1]{Cheng Yang}
\author[1]{Menglei Chai}
\author[1]{Spencer Ma}
\author[1]{Bowei Li}
\author[1]{Chen Cao}
\author[1]{Leo Chenghui Li}
\affiliation[1]{Persim Labs}
\affiliation[2]{Carnegie Mellon University}
\contribution[\dag]{Project lead}
\date{December 2026}
\copyrighttext{\textcopyright\ 2026 Persim Labs}

\metadata[Blog post with piano demos]{\url{https://persimlabs.ai/blog/announcement/\#closing-loop}}

\begin{document}
\maketitle

\begin{abstract}
Reinforcement learning (RL) is cheap in simulation, but its result is judged on the real robot. The sim-to-real gap is difficult to close because a policy can learn to exploit small errors in the simulator. To narrow this gap, we study how the simulator and the policy co-evolve. \textbf{Recursive Sim-to-Real} (\method{}) alternates between two parameter spaces. In the \emph{policy space}, it trains a residual policy on a reference trajectory by safe RL in the current simulator. In the \emph{simulation space}, it keeps the played trajectories fixed and re-fits the simulator's physical parameters to what the robot did. New rounds start from the best behavior that the robot has shown. We test \method{} on a bimanual robot with two 20-DoF hands (54 joints) that learns piano pieces from human video; the piano resets itself, and the keyboard's MIDI output provides a verifiable score for every run. LLM coding agents (Claude Opus~5.5 and OpenAI GPT-6.3-Astra) operate the loop. On its first attempt at Mozart's Turkish March, our robot makes 245 note errors in 45 seconds. After \method{}, it plays the same 368-note passage without a single wrong note. The robot achieves the same result on Canon in C and Jingle Bells. On \emph{F\"ur Elise}, it goes from 93 errors in its first test to none in only five iterations. A code-as-policy baseline that edits the same Canon trajectory directly on the robot gets no lower than 38 errors in 22 further versions. These results point toward robots that learn to close their own sim-to-real gap through physical self-improvement.
\end{abstract}

\vspace{-4pt}
{\setlength{\intextsep}{0pt}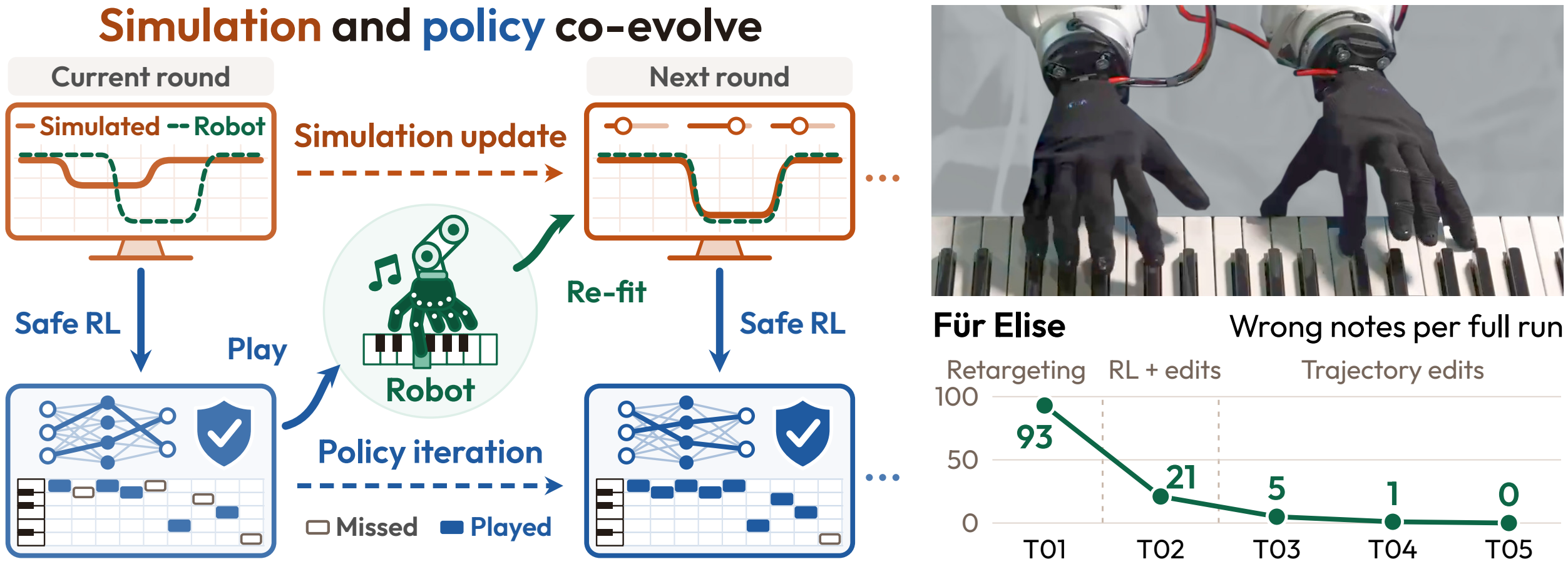
\begin{figure}[!ht]
\captionsetup{skip=5pt}
\centering
\input{figures/teaser}\unskip\par
\caption{\textbf{The simulator and the policy co-evolve.} Each round trains a policy in simulation, plays it on the robot, and re-fits the simulator to the real key presses. On \emph{F\"ur Elise}, wrong notes (missed or extra) fall from 93 to 0 in five full runs.}
\label{fig:teaser}
\end{figure}}

\section{Introduction}
\label{sec:intro}

Sim-to-real reinforcement learning has produced some of the most capable robot controllers to date, from in-hand manipulation~\cite{openai2020dexterous,akkaya2019rubik} to agile locomotion~\cite{hwangbo2019actuator,kumar2021rma}. The recipe is by now standard: build a simulator from the robot's description files, identify or randomize the parameters that matter~\cite{tobin2017dr,peng2018dynrand,tan2018minitaur}, train at scale, and deploy. It works best when the task forgives small physical errors, or when the policy can sense and correct them online.

Fine dexterous contact offers neither. When a robot hand plays the piano, a fingertip that lands a few millimeters off sounds the neighboring key, a key sounds after about $3^\circ$ of rotation, and an arm that tracks its command to within a few millimeters is already a large disturbance. A simulator assembled from URDF files and nominal dimensions is wrong about each of these by an amount that matters. The gap is large at the start: the first version of \emph{F\"ur Elise} made no error in simulation and 93 on the robot. Even after calibration, a policy that made 2 errors in our simulator made 14 on the robot.

One way out is to learn on the robot itself. Real-robot RL~\cite{kalashnikov2018qtopt,smith2022walk,luo2024hilserl} has no sim-to-real gap, but it has to explore on the hardware: one round of our policy training typically uses more than 100 hours of simulated playing, and random exploration next to a rigid keyboard would put the fingers at risk. We therefore explore in simulation and use the robot to evaluate and to measure.

Two obstacles keep the sim-to-real gap open. First, the simulator is usually fixed before learning starts, although the errors that matter are those along the trajectory the robot will eventually execute, which does not exist yet. Second, real evaluation is expensive, because a person normally has to reset the scene and judge the outcome. A piano removes the second obstacle: its keys return by themselves, and it reports every note over MIDI. Real feedback then becomes cheap enough to remove the first obstacle as well, and sim-to-real turns from a one-way transfer into a recursion.

We call the resulting procedure \textbf{Recursive Sim-to-Real} (\method{}, Figure~\ref{fig:teaser}). It adapts two sets of parameters in alternation:
\begin{itemize}
\item \textbf{Policy space} $\pol$: the weights of a network that outputs a residual on top of a reference joint trajectory. They are trained by safe RL, in simulation only.
\item \textbf{Simulation space} $\simp$: the physical parameters of the simulator, such as the keyboard pose, key heights and trigger angles, fingertip geometry, friction, and the response of arms and fingers. They are fitted to what the robot did with the trajectories it played.
\end{itemize}
New rounds start from the best behavior known to work on hardware, in the most faithful simulator so far: training continues from the policy that produced the best real trajectory, and this trajectory can also become the new reference. Once errors are rare, the trajectory is also refined directly, by small local corrections that are sized from robot measurements and verified on the robot.

LLM coding agents write and operate the loop: Claude Opus~5.5 for three of our four pieces, and OpenAI Codex with GPT-6.3-Astra, in a second implementation, for the fourth. This places the work next to recent agentic robotics systems~\cite{lu2026aspire,xiao2026enpire,zhang2026cleo}. Those systems ask what an agent should write; we ask which parameters a self-improving robot system should adapt, and when.

Our contributions are:
\begin{itemize}
\item We formalize \textbf{recursive sim-to-real} as alternating optimization over policy and simulation parameters, in which training restarts from the best real rollout (Section~\ref{sec:spaces}).
\item We implement it end to end, from human video to error-free runs on a 54-joint bimanual robot, without teleoperation or robot demonstrations (Section~\ref{sec:method}).
\item We evaluate it on four piano pieces and against a code-as-policy baseline (Section~\ref{sec:exp}), and analyze where the simulator stops being predictive and what limits further improvement (Section~\ref{sec:findings}).
\end{itemize}

\section{Recursive Sim-to-Real}
\label{sec:method}

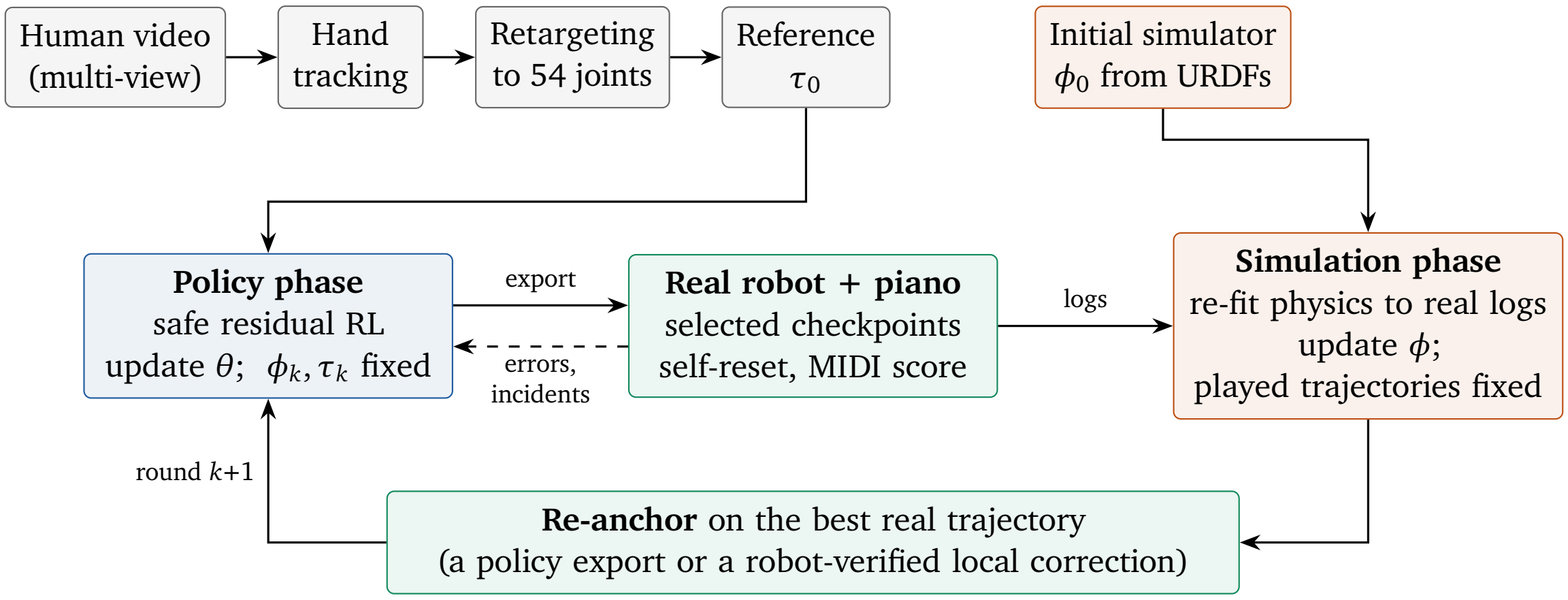
\begin{figure}[t]
\centering
\begin{tikzpicture}[
  font=\small,
  box/.style={draw,rounded corners=2pt,align=center,minimum height=9mm,inner sep=4pt},
  pbox/.style={box,draw=polc,fill=polc!8},
  sbox/.style={box,draw=simc,fill=simc!8},
  rbox/.style={box,draw=realc,fill=realc!8},
  gbox/.style={box,draw=black!60,fill=black!4},
  arr/.style={-{Stealth[length=2mm]},semithick}]
\node[gbox] (vid) {Human video\\(multi-view)};
\node[gbox,right=5mm of vid] (trk) {Hand\\tracking};
\node[gbox,right=5mm of trk] (ret) {Retargeting\\to 54 joints};
\node[gbox,right=5mm of ret] (ref) {Reference\\$\reft_0$};
\node[sbox,right=14mm of ref] (sim0) {Initial simulator\\$\simp_0$ from URDFs};
\draw[arr] (vid)--(trk); \draw[arr] (trk)--(ret); \draw[arr] (ret)--(ref);
\node[pbox,below=14mm of trk,xshift=-8mm,text width=33mm] (rl) {\textbf{Policy phase}\\ safe residual RL\\ update $\pol$;\ \ $\simp_k,\reft_k$ fixed};
\node[rbox,right=17mm of rl,text width=33mm] (real) {\textbf{Real robot + piano}\\ selected checkpoints\\ self-reset, MIDI score};
\node[sbox,right=17mm of real,text width=35mm] (fit) {\textbf{Simulation phase}\\ re-fit physics to real logs\\ update $\simp$;\\ played trajectories fixed};
\node[rbox,below=9mm of real,text width=80mm] (anc) {\textbf{Re-anchor} on the best real trajectory\\ (a policy export or a robot-verified local correction)};
\draw[arr] (ref.south) |- ($(rl.north)+(0,5mm)$) -- (rl.north);
\draw[arr] (sim0.south) -- ($(sim0.south)+(0,-3mm)$) -| (fit.north);
\draw[arr] ($(rl.east)+(0,2mm)$)--node[above,font=\scriptsize]{export}($(real.west)+(0,2mm)$);
\draw[arr,dashed] ($(real.west)+(0,-2mm)$)--node[below,font=\scriptsize,align=center]{errors,\\incidents}($(rl.east)+(0,-2mm)$);
\draw[arr] (real)--node[above,font=\scriptsize]{logs}(fit);
\draw[arr] (fit.south) |- (anc.east);
\draw[arr] (anc.west) -| node[pos=0.75,left,font=\scriptsize]{round $k{+}1$} (rl.south);
\end{tikzpicture}
\caption{\textbf{Recursive sim-to-real.} A human performance is retargeted into a reference trajectory $\reft_0$, and a simulator $\simp_0$ is assembled from URDFs. The loop then alternates between two parameter spaces. \textcolor{polc}{\emph{Policy phase}}: with the simulator fixed, a residual policy is trained and selected checkpoints are played on the \textcolor{realc}{real robot}, which resets and scores itself. \textcolor{simc}{\emph{Simulation phase}}: with the played trajectories fixed, the simulator is re-fitted to bring simulated and real outcomes together. The next round starts from the best real trajectory.}
\label{fig:overview}
\end{figure}

Figure~\ref{fig:overview} shows the whole system. A human performance is turned into a first reference trajectory (Section~\ref{sec:pipeline}). The loop then alternates between two parameter spaces and restarts from the best real trajectory (Section~\ref{sec:spaces}). Its policy phase trains a residual policy by safe RL (Section~\ref{sec:rl}); its simulation phase fits the physics to what the robot did (Section~\ref{sec:simphase}).

\subsection{From Human Video to a Reference Trajectory}
\label{sec:pipeline}

\method{} needs a reference trajectory $\reft_0$ and a simulator $\simp_0$ to start; neither has to be good (Appendix~\ref{app:frontend}).

\para{Hand tracking.} The only demonstrations are multi-view videos of a pianist, who wears no gloves or markers. Our internal hand tracking gives 21 3D keypoints per hand. Notes come from the keyboard's MIDI or, for the Canon, from an audio transcription~\cite{kong2021transcription}. A rigid fit places the keyboard in the camera frame so that fingertips lie on the correct keys at note onsets, and each note is assigned to the finger nearest to its key.

\para{Retargeting.} The reference moves the robot's 54 joints: two 7-DoF arms, each with a 20-DoF five-finger hand. A learned pose controller solves bimanual inverse kinematics so that the wrists follow the pianist's palms. With the arms fixed, the 40 finger joints are then optimized so that each assigned fingertip presses its key to a target depth, idle fingers keep clearance, and the pose stays close to the human's. The result is filtered, rate-limited and checked for collisions against the CAD model.

\para{Initial simulator.} $\simp_0$ is assembled from the URDFs of the arms and hands with nominal gains and a parametric keyboard with 61 hinged keys. A key sounds when its angle exceeds a trigger threshold and re-arms below a release threshold. We used Isaac Lab~\cite{mittal2023orbit,isaaclab2025} at first and MuJoCo~\cite{todorov2012mujoco} later, with the same method.

\para{Quality of the first trajectory.} The first trajectory is poor on the robot, and the simulator underestimates how poor. Played as retargeted, the Jingle Bells reference makes 145 errors on 194 notes, most of them presses that stop a few millimeters short of the trigger; the simulator had predicted 111. The first versions of the Turkish March and \emph{F\"ur Elise} make 245 and 93 errors, where simulation had predicted 171 and none (Figure~\ref{fig:main}). The front end only has to supply the musical intent, plausible hand shapes and a starting point in joint space. Being correct on the robot is the job of the recursion.

\subsection{Recursive Sim-to-Real: Two Parameter Spaces and One Anchor}
\label{sec:spaces}

Let $\reft\in\mathbb{R}^{T\times 54}$ be a reference joint trajectory and $\pi_{\pol}$ a policy that outputs a bounded residual on it. Rolling out $\pi_\pol$ in a simulator with parameters $\simp$ and passing the result through the rate and acceleration limiters $\Pi$ that protect the hardware yields the command trajectory
\begin{equation}
u(\pol;\simp,\reft)\;=\;\Pi\big(\reft+\Delta_{\pol}(\simp,\reft)\big),
\end{equation}
which is what the robot plays. Let $\Ereal(u)$ be the number of errors (missed plus extra notes) that the robot makes when playing $u$, and $\Esim(u;\simp)$ the number that the simulator predicts. We care about $\Ereal$ but can only optimize $\Esim$ at scale. Sim-to-real fails precisely when lowering the second does not lower the first. \method{} updates one of three objects at a time.

\para{Policy phase (update $\pol$).} With the simulator $\simp_k$ and the reference $\reft_k$ fixed, we solve a safe RL problem in the form of a constrained Markov decision process~\cite{altman1999cmdp},
\begin{equation}
\pol_k\;\approx\;\arg\max_{\pol}\ \mathbb{E}_{\simp\sim\mathcal{D}(\simp_k)}\big[J(\pol;\simp,\reft_k)\big]
\quad\text{s.t.}\quad \rho_j(\pol)\le d_j\ \ \forall j,
\label{eq:policy}
\end{equation}
where $J$ is a note-level reward, $\mathcal{D}(\simp_k)$ a narrow randomization around the current simulator, and $\rho_j$ are expected safety costs with limits $d_j$. Selected checkpoints are exported and played on the robot. Real runs are never used as training data for the policy; they act on it by selecting the starting point, fitting $\simp$, and setting targets and constraints.

\para{Simulation phase (update $\simp$).} With all trajectories frozen, the simulator is changed so that it explains the robot:
\begin{equation}
\simp_{k+1}\;\approx\;\arg\min_{\simp}\ \sum_{u\in\mathcal{D}_k} d\big(\mathrm{Sim}_{\simp}(u),\ \mathrm{Real}(u)\big),
\label{eq:sim}
\end{equation}
where $\mathcal{D}_k$ contains the logs of the trajectories played so far and of dedicated probe motions, and $d$ compares error counts, per-note outcomes, the ranking of trajectories, and continuous quantities such as fingertip depth.

\para{Re-anchoring (choose the next starting point).} Let the \emph{anchor} $u^\star_k$ be the trajectory with the lowest real error so far,
\begin{equation}
u^\star_k\;=\;\arg\min_{u\in\mathcal{U}_k}\ \widehat{E}_{\mathrm{real}}(u),
\label{eq:anchor}
\end{equation}
where $\widehat{E}_{\mathrm{real}}$ is the mean over repeated runs and $\mathcal{U}_k$ contains the current reference, the policy exports, and robot-verified local corrections of them (Section~\ref{sec:simphase}). The next round starts from the anchor in one of two ways. On the Turkish March and Jingle Bells, the reference moves: $\reft_{k+1}=u^\star_k$, and the actor's output layer is reset to zero, so that training starts from what the robot has already played. On the Canon, the original reference stays, and training resumes from the checkpoint that produced $u^\star_k$. In the last Canon rounds, the policies so far are frozen as well, and a new residual is trained only in short windows around the notes that the robot still got wrong.

\para{Why alternate?} If only $\pol$ is trained, the policy overfits to whatever is wrong in $\simp$: its presses become just deep enough for the simulated trigger, and its fingertips just clear of the simulated neighbor. If $\simp$ is fitted while the trajectory also changes, the fit chases a moving target. Freezing the played trajectories calibrates the simulator where the next round of RL will explore, and re-anchoring turns real progress into a ratchet. Algorithm~\ref{alg:rs2r} summarizes the loop.

\begin{algorithm}[t]
\caption{Recursive sim-to-real (\method{})}
\label{alg:rs2r}
\small
\begin{algorithmic}[1]
\Require reference $\reft_0$ from retargeting; simulator $\simp_0$ from URDFs or an earlier piece; constraint set $\mathcal{C}$
\State $u^\star\gets\reft_0$
\For{round $k=0,1,2,\dots$}
  \State start $\pol$ from $u^\star$: with zero residual if $\reft_k=u^\star$, otherwise from the checkpoint that produced $u^\star$
  \Repeat \Comment{\textcolor{polc}{policy phase}: $\simp_k,\reft_k$ fixed}
     \State train $\pol$ by safe RL under $\mathcal{C}$ in $\mathrm{Sim}_{\simp_k}$ and export a trajectory $u$
     \State \textbf{if} $u$ passes the safety gates \textbf{then} play it on the \textcolor{realc}{real robot} and add its logs to $\mathcal{D}$
     \State turn new safety stops and systematic errors into constraints or targets in $\mathcal{C}$
  \Until{the real error stops improving}
  \State optionally refine the best trajectory by robot-measured local corrections (Section~\ref{sec:simphase})
  \State $\simp_{k+1}\gets$ fit to $\mathcal{D}$, accepted only if it predicts the robot better than $\simp_k$ \Comment{\textcolor{simc}{simulation phase}}
  \State $u^\star\gets$ tested trajectory with the lowest real error; $\reft_{k+1}\gets u^\star$ or $\reft_k$ \Comment{re-anchor}
\EndFor
\end{algorithmic}
\end{algorithm}

\para{The robot as an automatic evaluator.} Between runs the arms return to a park pose and the keys return by themselves. A run is scored from the keyboard's MIDI: played notes are matched one-to-one to reference notes of the same pitch within at most 150\,ms, and every unmatched reference note (missed) or played note (extra) is one error. Each run also logs joint positions and motor currents, which are the training data of the simulation phase. Runs can proceed unattended.

\para{Gates.} A trajectory is played only if a check against the CAD models finds no contact other than fingertips on keys, all joints stay within their position and speed limits, and the simulated following error stays below the hardware guard.

\para{Agents.} The loop is run by sessions of a coding agent with fixed roles: a \emph{trainer} owns retargeting, RL and simulator changes; a \emph{robot operator} is the only session allowed to move the robot; and a \emph{monitor} enforces the protocol. A human set goals, gave standing approvals and repaired hardware.

\subsection{Policy Phase: Safe Residual RL}
\label{sec:rl}

\para{Policy.} The policy runs at 60\,Hz. It observes the joint state, the reference and its near future, the fingertip positions, the key angles, and the upcoming notes, and outputs a residual of at most 0.12\,rad on arm joints and 0.45\,rad on finger joints. Actor and critic are four-layer MLPs trained with PPO~\cite{schulman2017ppo}; episodes start from random frames of the piece~\cite{peng2018deepmimic}. A new piece can inherit the network of an earlier one: the Jingle Bells policy started from the Turkish March policy with its output layer zeroed. Table~\ref{tab:hparams} in Appendix~\ref{app:rl} lists the settings.

\para{Reward.} The reward is defined on notes. It pays for target keys that are pressed within their onset window and held, and penalizes missed notes, keys that sound without being asked, keys that are pushed part of the way to their trigger outside a note, and late releases. Tracking terms keep the hands close to the reference, which preserves the human hand shape. Targets for single notes (a minimum depth, a lateral offset, a clearance) are added from real results: for a note that the robot got wrong, the clearance in simulation is set to the real trigger threshold plus the sim-to-real deficit measured at that spot.

\para{Safety constraints from incidents.} Safe RL usually bounds the expected cumulative cost of a policy~\cite{altman1999cmdp,geibel2005risk,achiam2017cpo}; we bound the average cost per step, with the Lagrangian method~\cite{ray2019benchmarking,stooke2020pid}. Whenever the real robot stops, or a collision check rejects an export, the condition is written as a cost $C_j$ in the simulator with its own multiplier, updated once per PPO iteration,
\begin{equation}
\lambda_j\leftarrow\mathrm{clip}\big(\lambda_j+\eta\,(\rho_j-d_j),\ \lambda_{\min},\ \lambda_{\max}\big),\qquad r\leftarrow r-\textstyle\sum_j\lambda_j\min(C_j,c_j),
\end{equation}
where $\rho_j$ is the average cost in that iteration, measured as a violation rate or a normalized mean, and $c_j$ a clipping value. The set started with hand--hand clearance, clearance to piano and table, finger current and following error, and grew with every new kind of incident.

\para{Export.} The policy observes simulated key angles, which the real robot cannot sense. We therefore deploy its behavior, not the network: one deterministic rollout in the nominal simulator becomes a fixed 54-joint trajectory. The policy's feedback corrects simulated physics, so it helps on the robot only as far as the simulator is faithful along that trajectory. Narrow domain randomization makes the trajectory tolerant to the remaining model error; it does not replace calibration.

\subsection{Simulation Phase: Fitting Physics to Real Experience}
\label{sec:simphase}

When the real error of a training line stops improving, further RL in the same simulator mostly exploits its errors. We then freeze the trajectories and change the simulator. If no change makes it predict the robot better, the deficit measured on the robot goes into the reward targets instead (Section~\ref{sec:rl}).

\para{What is adapted.} Table~\ref{tab:simparams} lists the four families of parameters: where things are, when a key sounds, how commands become motion, and what touches what.

\para{How it is adapted.} Quantities that can be measured are measured: in probe motions, the robot presses single keys slowly and quickly, which gives key heights and trigger and release angles. The others are fitted to rollouts, with two replay modes that separate causes. A \emph{measured-joint replay} drives the simulator with the joint angles that the robot reached, which isolates the model of contact and keys. A \emph{commanded replay} drives it with the commands, which tests the whole chain. The agents propose changes from the notes on which robot and simulator disagree and evaluate them on the archived runs.

\para{Acceptance.} A new simulator replaces the current one only if it predicts the robot better on the archived trajectories, judged by the rank correlation and the gap between simulated and real error counts, by per-note agreement, and by its recall of the robot's recurring wrong notes. Judging by outcomes matters because component errors compensate each other: we rejected a more accurate arm model because, with it, the simulator no longer ranked the played versions correctly.

\begin{table}[t]
\centering
\small
\caption{\textbf{Simulation parameters adapted by \method{}}, with representative values.}
\label{tab:simparams}
\begin{tabular}{@{}L{2.5cm}L{5.6cm}L{7.4cm}@{}}
\toprule
Family & Parameters & Initial $\rightarrow$ adapted \\
\midrule
Geometry & keyboard pose, key heights, fingertip pads & keyboard shifted by 2--7\,mm and $0.3^\circ$; single keys up to 5\,mm off their nominal height; pads of thumb, index and middle finger 1.5--4.5\,mm thicker\\
Key mechanics & trigger, release and re-arm levels, stiffness, damping, friction & nominal 3-mm travel $\rightarrow$ measured trigger at $3.15^\circ$, scaled per key by 0.85--1.3 (Canon) or 0.99--1.86 (Turkish March); friction $0.5\rightarrow0.6$--$0.7$ (robot) and $0.15$ (keys)\\
Actuation & arm response, finger stiffness and delay & ideal PD $\rightarrow$ fitted multi-joint response with 24--40\,ms lag; finger stiffness $7.0\rightarrow2.2$--$5.6$\,N\,m/rad\\
Collision & hulls of the finger links & convex hulls decomposed or shrunk where they touched neighboring keys\\
\bottomrule
\end{tabular}
\end{table}

\para{Local corrections of the anchor.} Once errors are rare, each one is a millimeter-scale event at a single note, which the simulator may not resolve. We then refine the anchor directly, with the logic of the simulation phase applied at one spot: measure what the robot did, compare it with the command, and change the command by the measured deficit.

Each missed or extra note is attributed to a finger by forward kinematics of the measured joints and classified by mechanism: a press that is too shallow, a fingertip off center, a neighboring key caught in passing, a fast repeat that does not re-arm, or a landing displaced by arm lag. The correction is an edit within a short window with smooth ramps. It deepens or widens a press, shifts or lifts a fingertip, moves a press or release in time, re-fingers a passage, or transplants the motion of a well-played repetition of the same figure. Edits are designed in the frame of the \emph{measured} arm trajectory, because the real arm lags its command, and depth edits are widened in time, because the finger low-passes a short, deep command. An edited trajectory passes the same gates and robot runs as a policy export. The tempo is never changed.

\section{Piano Experiments}
\label{sec:exp}

We ask whether the recursion takes pieces of different difficulty to error-free playing (Section~\ref{sec:main}), and whether direct editing on the robot would have been enough (Section~\ref{sec:comparison}).

\subsection{Experimental Setup and Metrics}
\label{sec:setup}

\para{Robot and instrument.} Two 7-DoF arms, each with a 20-DoF five-finger hand, sit in front of a 61-key electronic keyboard; all 54 joints are position-controlled. A deployed behavior is a 54-joint command trajectory. The robot plays it without sensing the keys, and a guard layer stops the motion on excessive following error or motor current. Every run logs the keyboard's MIDI, the arm joints at 500\,Hz, and the positions and currents of the fingers at about 100\,Hz.

\para{Pieces.} We use four two-hand pieces, always played at the human's tempo: a 48-s excerpt of Pachelbel's \textbf{Canon} (``Canon in C'' in our announcement~\cite{persim2026blog}), a 45-s excerpt of Mozart's \emph{Rondo alla Turca} (\textbf{Turkish March}), which is faster and has repeated notes and thumb crossings, a 29-s arrangement of \textbf{Jingle Bells}, and Beethoven's \textbf{F\"ur Elise} (76\,s with lead-in and tail). Videos of the robot playing the Canon, the Turkish March and \emph{F\"ur Elise} are on the announcement page, \url{https://persimlabs.ai/blog/announcement/\#closing-loop}. The Canon starts from a version that the baseline of Section~\ref{sec:comparison} had reached, the other pieces from their retargeted references. A stumble of the pianist was removed from the Canon reference during the project, which leaves 269 of 271 notes; its last iteration and all later results are scored against this revised reference.

\para{Two implementations.} The Canon, the Turkish March and Jingle Bells were learned by the implementation described in Section~\ref{sec:method}; all its sessions ran Claude Opus~5.5 in Claude Code. \emph{F\"ur Elise} was learned by a second implementation of the loop, written and run by OpenAI Codex with GPT-6.3-Astra. It reused the robot model, the keyboard calibration and the safety layer, but no notes, trajectories, corrections or policies of the other pieces. After each of the first two tests, it fitted a simulator to that run and trained a small policy with PPO that edits fingertip positions and timing in short windows around wrong notes. Later versions added local edits aimed at the errors measured on the robot. Each version builds on the one before, so the anchor moves after every test (Appendix~\ref{app:elise}).

\para{Errors.} An \emph{error} is a missed or an extra note, so a wrong key costs two. For each version of a trajectory we report the errors of the \emph{worst} of its first three complete runs. An error count of 0 therefore means that all three runs were error-free, which is our criterion for success. For \emph{F\"ur Elise}, every version was played once. Replaying the same trajectory changes the count by only a few errors, so most errors are systematic.

\para{Accepted iterations.} We measure progress in accepted iterations, not in time. A new version of the trajectory is \emph{accepted} when it makes fewer errors on the robot than every earlier version. The first version of a piece is iteration~1, and we stop counting at the first error-free version. Versions that were tested and rejected are not counted, so the number measures the length of the improvement path and not the total use of the robot.

\para{Note length and hand shape.} Wrong notes are not the whole performance: notes should last as long as the pianist's, and fingers that are not playing should rest near the keys as a pianist's do. The \emph{note-length error} is the mean of $|d_{\mathrm{robot}}-d_{\mathrm{ref}}|/d_{\mathrm{ref}}$ over notes of at least 0.25\,s, with durations from MIDI key-down to key-up. The \emph{idle anomaly} is the share of idle time in which a finger is held too high, clawed, displaced sideways, too low, or far from the pianist's joint angles, computed from the measured joints of the robot (Appendix~\ref{app:metrics}). Once a piece is error-free, a last stage of the same loop improves both under a stricter acceptance rule: a version replaces the current one only if its first three complete runs are error-free and neither note length nor hand shape gets noticeably worse.

\subsection{Main Results}
\label{sec:main}

\finding{1}{All four pieces reach error-free playing in at most 34 accepted iterations, from 48--245 errors at the start. Reference fixes remove the gross errors, safe RL makes the large coordinated changes, and local corrections remove the last errors.}

\begin{table}[t]
\centering
\small
\caption{\textbf{Errors on the real robot after each stage of the loop} (worst of three complete runs), and the number of accepted iterations. \textbf{0}: three consecutive complete runs without an error. $^\dagger$Second implementation: one run per version, and its RL stage includes local edits. $^\ddagger$The common version and the 6 of 22 later versions that the baseline's own agents adopted; under the rule for \method{} it would be 4. ``---'': stage not used.}
\label{tab:main}
\begin{tabular}{@{}lrrrrrr@{}}
\toprule
 & & & \multicolumn{3}{c}{Errors after} & Accepted\\
\cmidrule(lr){4-6}
Piece & Notes & Start & reference fixes & residual RL & local corrections & iterations\\
\midrule
Canon & 271 & 48 & --- & 4 & \textbf{0} & 19\\
Canon, baseline from the same version & 271 & 48 & --- & --- & 38 & 7$^\ddagger$\\
Turkish March & 368 & 245 & 131 & 38 & \textbf{0} & 34\\
Jingle Bells & 194 & 145 & 37 & 17 & \textbf{0} & 8\\
\emph{F\"ur Elise}$^\dagger$ & 292 & 93 & --- & 21 & \textbf{0} & 5\\
\bottomrule
\end{tabular}
\end{table}

\begin{figure}[t]
\centering
\begin{tikzpicture}[stage/.style={font=\scriptsize,text=black!65,align=center}]
\begin{groupplot}[
  group style={group size=2 by 2,horizontal sep=1.25cm,vertical sep=1.75cm},
  width=0.52\linewidth,height=5.0cm,
  ymode=log,ymin=0.15,ymax=600,
  ytick={0.2,1,10,100},yticklabels={0,1,10,100},
  title style={font=\small,yshift=-1.8mm},
  label style={font=\footnotesize},tick label style={font=\scriptsize},
  grid=major,grid style={black!8},unbounded coords=jump]
\nextgroupplot[title={(a) Canon},xmin=0,xmax=20,xtick={1,5,10,15,19},ylabel={Errors},
  legend style={font=\scriptsize,at={(1.08,1.22)},anchor=south,legend columns=3,draw=black!30}]
\addplot[realc,very thick,mark=*,mark size=1.4pt] coordinates
 {(1,48)(2,34)(3,31)(4,29)(5,25)(6,22)(7,21)(8,20)(9,19)(10,17)(11,16)(12,14)(13,13)(14,8)(15,6)(16,4)(17,3)(18,1)(19,0.2)};
\addlegendentry{\method{}, real robot}
\addplot[simc,thick,dashed,mark=triangle*,mark size=1.7pt,mark options={solid}] coordinates
 {(1,55)(2,5)(3,3)(4,2)(5,2)(6,1)(7,1)(8,2)(9,2)(10,2)(11,2)(12,2)(13,2)(14,1)(15,1)(16,0.2)(16.5,nan)(17,23)(18,23)(19,28)};
\addlegendentry{simulator's prediction}
\addplot[basec,thick,mark=square*,mark size=1.3pt] coordinates {(1,48)(2,44)(3,44)(4,44)(5,44)(6,47)(7,38)};
\addlegendentry{code-as-policy baseline, real robot}
\draw[basec,thick,densely dotted] (axis cs:7,38)--(axis cs:16.4,38);
\node[font=\scriptsize,text=black!70,anchor=south] at (axis cs:11.8,38) {best of the baseline: 38};
\draw[black!40,dashed] (axis cs:16.5,0.15)--(axis cs:16.5,600);
\node[stage] at (axis cs:8.5,300) {residual RL};
\node[stage] at (axis cs:18.25,300) {local};
\nextgroupplot[title={(b) Turkish March},xmin=0,xmax=35,xtick={1,10,20,30}]
\addplot[realc,very thick,mark=*,mark size=1.4pt] coordinates
 {(1,245)(2,239)(3,234)(4,131)(5,126)(6,112)(7,103)(8,87)(9,80)(10,71)(11,65)(12,63)(13,62)(14,58)(15,53)(16,52)(17,45)(18,38)(19,37)(20,35)(21,28)(22,27)(23,22)(24,21)(25,20)(26,17)(27,16)(28,13)(29,11)(30,5)(31,4)(32,3)(33,1)(34,0.2)};
\addplot[simc,thick,dashed,mark=triangle*,mark size=1.7pt,mark options={solid}] coordinates
 {(1,171)(2,181)(3,152)(4,133)(5,133)(6,108)(7,101)(8,86)(9,64)(10,72)(11,59)(12,62)(13,58)(14,51)(15,48)(16,50)(17,48)(18,49)(19,nan)(20,50)(21,50)(22,51)(23,47)(24,nan)(25,nan)(26,nan)(27,nan)(28,20)(29,19)(30,20)(31,20)(32,20)(33,19)(34,20)};
\draw[black!40,dashed] (axis cs:4.5,0.15)--(axis cs:4.5,600);
\draw[black!40,dashed] (axis cs:18.5,0.15)--(axis cs:18.5,600);
\node[stage,anchor=west] at (axis cs:0.5,0.5) {ref.};
\node[stage] at (axis cs:11.5,0.5) {residual RL};
\node[stage] at (axis cs:24.7,0.5) {local corrections};
\nextgroupplot[title={(c) Jingle Bells},xmin=0.5,xmax=8.5,xtick={1,...,8},xlabel={Accepted iteration},ylabel={Errors}]
\addplot[realc,very thick,mark=*,mark size=1.4pt] coordinates
 {(1,145)(2,69)(3,47)(4,37)(5,17)(6,7)(7,3)(8,0.2)};
\addplot[simc,thick,dashed,mark=triangle*,mark size=1.7pt,mark options={solid}] coordinates
 {(1,111)(2,64)(3,58)(4,64)(5,7)(6,6)(7,6)(8,5)};
\draw[black!40,dashed] (axis cs:4.5,0.15)--(axis cs:4.5,600);
\draw[black!40,dashed] (axis cs:5.5,0.15)--(axis cs:5.5,600);
\node[stage] at (axis cs:2.5,0.5) {reference};
\node[stage] at (axis cs:5,0.5) {RL};
\node[stage] at (axis cs:6.3,0.5) {local};
\nextgroupplot[title={(d) \emph{F\"ur Elise}, second implementation},xmin=0.5,xmax=5.5,xtick={1,...,5},xticklabels={T01,T02,T03,T04,T05},xlabel={Accepted iteration (test)}]
\addplot[realc,very thick,mark=*,mark size=1.4pt] coordinates {(1,93)(2,21)(3,5)(4,1)(5,0.2)};
\draw[black!40,dashed] (axis cs:1.5,0.15)--(axis cs:1.5,600);
\draw[black!40,dashed] (axis cs:2.5,0.15)--(axis cs:2.5,600);
\node[stage] at (axis cs:2,0.6) {RL and\\local};
\node[stage] at (axis cs:3.5,60) {local corrections};
\end{groupplot}
\end{tikzpicture}
\caption{\textbf{Errors against accepted iterations} (worst of three runs; log scale, the bottom line is zero). On the Canon, both methods start from the same version, and the baseline's points are the versions that its agents adopted. Vertical lines separate the stages of Table~\ref{tab:main}. Triangles: the simulator's prediction, rounded; it was recorded before the version was played, except for the common version of the Canon, and is missing where a locally corrected version was not simulated again. The last three predictions for the Canon come from the later simulator in MuJoCo. For \emph{F\"ur Elise}, the simulator that had not been fitted to its runs predicted zero errors for all five versions.}
\label{fig:main}
\end{figure}
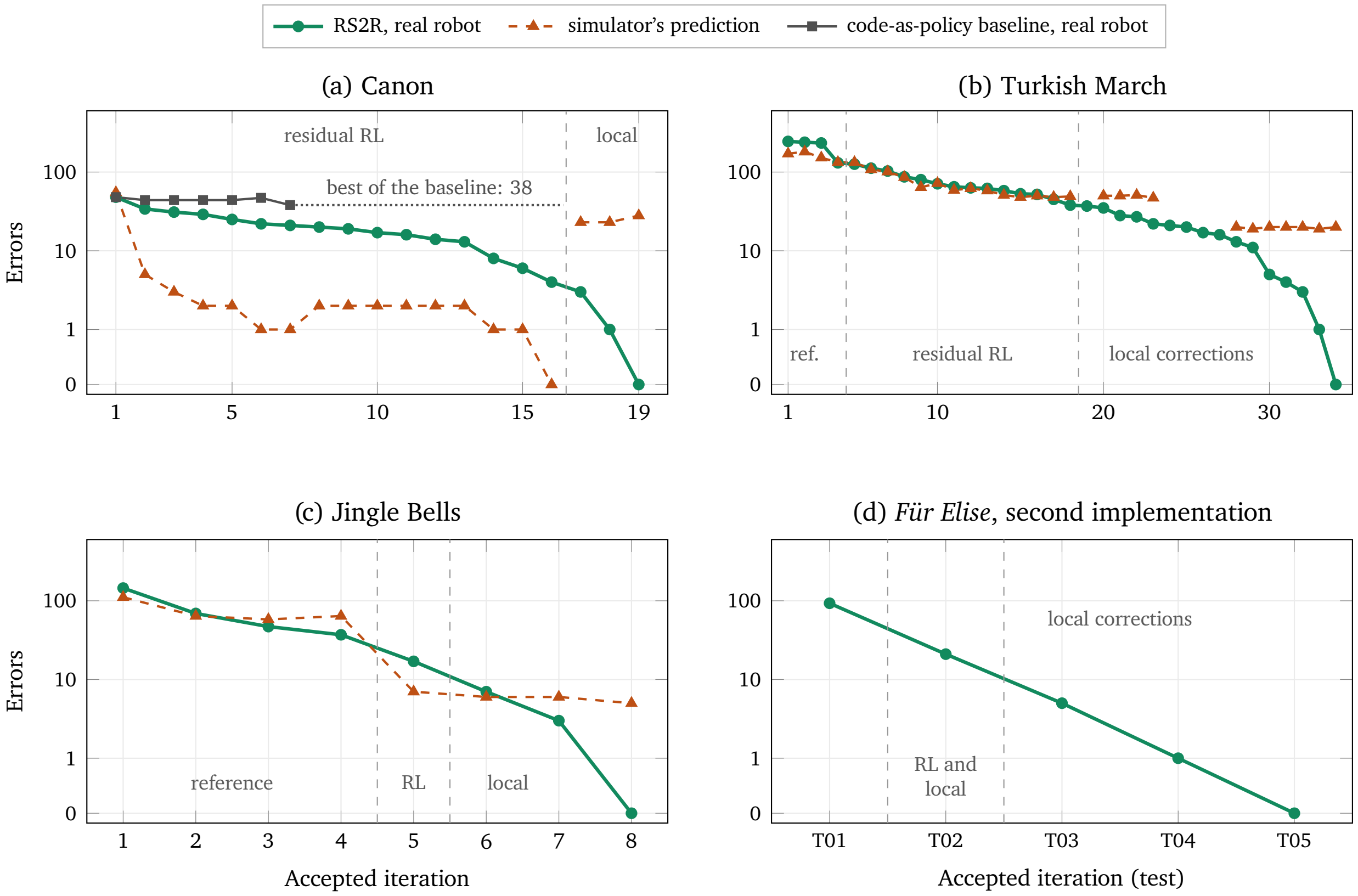

\begin{figure}[t]
\centering
\input{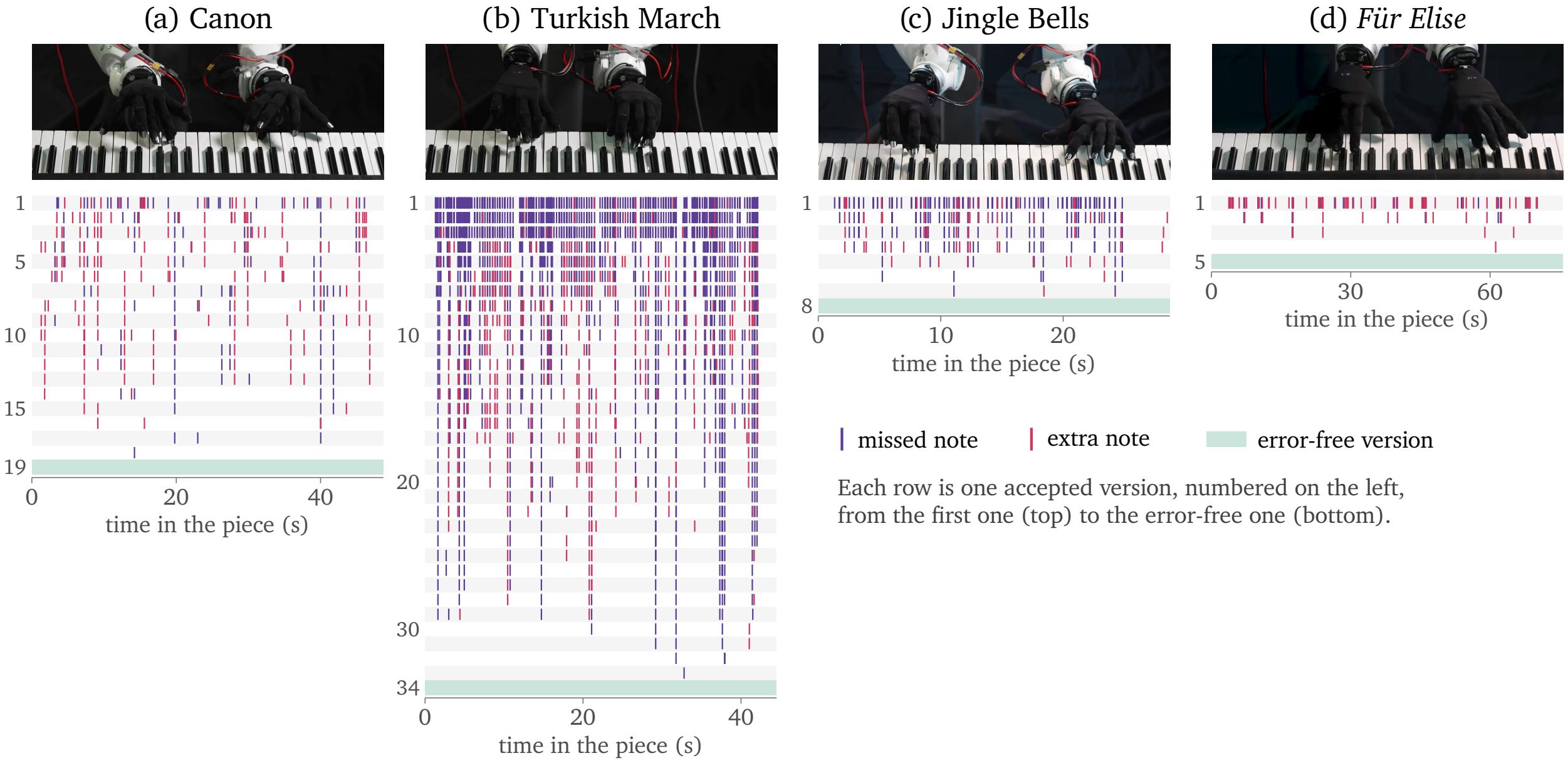}
\caption{\textbf{Every wrong note on the way to error-free playing.} Top: the robot playing the four pieces (stills from our published videos). Bottom: one row per accepted version and one mark per wrong note of its worst run, at its time in the piece. The first row of the Canon is the common version. For \emph{F\"ur Elise}, every version was played once.}
\label{fig:notes}
\end{figure}

Table~\ref{tab:main} and Figure~\ref{fig:main} summarize the results, and Figure~\ref{fig:notes} shows where in the music the wrong notes were. They tend to stay in place: depending on the piece, 54 to 79\% of the wrong notes of an accepted version were already wrong, at the same place, in the accepted version before it. This is what makes them correctable one by one.

\para{Canon.} The first safe RL policy made 20 errors in simulation and 79 on the robot, a textbook sim-to-real failure, and none of the first 13 versions beat the starting version with its 48 errors. Almost nine in ten of the missed notes belonged to the two thumbs and the right index finger. With reward targets for these fingers, set from the robot's measurements, and a narrow randomization of the keyboard position, the next two versions made 34 and 31 errors, in the same simulator, which had predicted almost no gain. Three rounds then restarted from the policy with 31 errors, each in a further re-fitted simulator, and reached 29, 22 and 21. Since the starting point was the same, these gains came from the simulator and from the targets and constraints that changed with it. A fourth re-fit did worse (28) and was dropped. After that, the simulator changed only in the pad of one finger. Further targets and constraints measured on the robot, and repairs in short windows, lowered the errors to 4 at iteration~16. Local corrections, the last of them applied to a later policy that was trained in MuJoCo with extra note-length terms, removed the rest.

\para{Turkish March.} This piece started from the raw retargeted reference, on which a policy shared by several pieces made 245 errors. Correcting press depth, wrist height and keyboard pose in the reference, together with a policy for this piece alone, brought it to 131. Safe residual RL in successively re-fitted simulators reached 80 at iteration~9. From then on the simulator stayed the same. Further RL reached 71, and three rounds of re-anchoring, each with the best real trajectory as the new reference and the residual reset to zero, went on to 52, 45 and 38 (iteration~18). Local corrections removed the rest.

\para{Jingle Bells.} With the simulator and the network of the Turkish March to start from, a single pass of the loop was enough. The first runs showed the right-hand fingertips stopping 4--5\,mm short. Corrections of the reference sized from the measured depths brought 145 errors to 37, one round of RL, started from the reference with 47 errors, reached 17, and three accepted sets of local corrections removed the rest.

\para{\emph{F\"ur Elise}.} The second implementation needed five tests. The retargeted reference made 93 errors in test T01, although the simulator had predicted none. The second version, with 10 edits found by RL and 150 local edits, made 21. Versions with 29, 27 and one further local edits made 5, 1 and 0. The loop thus carries over to another agent and code base. By the time of these tests, however, the robot model, the calibration and the safety layer had matured on the other pieces, so the five iterations are not comparable with the counts above.

\para{Moved keyboard.} When the keyboard had been moved and put back by hand, the loop restored error-free playing of the Canon and the Turkish March in 3 and 2 accepted iterations (Appendix~\ref{app:displace}).

\begin{table}[t]
\centering
\small
\caption{\textbf{Note length and hand shape on the robot}, from the first error-free version to the final one. All versions are error-free. Lower is better.}
\label{tab:beyond}
\begin{tabular}{@{}lrrrrrr@{}}
\toprule
 & Accepted & \multicolumn{2}{c}{Note-length error} & & \multicolumn{2}{c}{Idle anomaly, right / left (\%)}\\
\cmidrule(lr){3-4}\cmidrule(l){6-7}
Piece & iterations & first & final & & first & final\\
\midrule
Canon & 4 & 0.43 & 0.40 & & 33 / 43 & 24 / 29\\
Turkish March & 3 & 0.47 & 0.44 & & 23 / 23 & 22 / 22\\
Jingle Bells & 6 & 0.70 & 0.05 & & 42 / 18 & 30 / 16\\
\bottomrule
\end{tabular}
\end{table}

\para{Note length and hand shape.} The last stage took 4, 3 and 6 accepted iterations on the Canon, the Turkish March and Jingle Bells (Table~\ref{tab:beyond}). On Jingle Bells the note-length error fell from 0.70 to 0.05. This was not a matter of timing alone: keys rose in the middle of a hold because the real fingertip sat 3--6\,mm shallower than commanded. Holds designed in the frame of the measured arm, with the finger command advanced by its fitted lag, brought the error to 0.21, and corrections of thumb holds and releases to 0.05. On the Canon and the Turkish March the gains in note length are small, and idle fingers had already been moved closer to the pianist's pose while the last errors were being removed; before that, their idle anomaly was 58\,/\,72\% and 55\,/\,70\%. On \emph{F\"ur Elise}, the note-length error fell from 0.20 to 0.10 over the five tests.

As with the last wrong notes, these gains came from local corrections and not from RL. We also trained policies with rewards for note length or idle posture. On the Canon, one of them held notes longer but brought back 11 to 15 wrong notes; it became the basis of the last local corrections. No checkpoint improved the target without adding wrong notes or failing the collision and posture checks.

\subsection{Comparison with Code-as-Policy}
\label{sec:comparison}

\finding{2}{From the same version of the Canon, \method{} reaches zero errors, whereas direct editing on the robot gets no lower than 38 in 22 further versions.}

\para{Baseline.} Before \method{}, the same robot learned the Canon by physical self-improvement without simulation, in the code-as-policy style~\cite{liang2023cap,lu2026aspire,xiao2026enpire}. The policy is a program: the retargeted trajectory plus a growing set of parameterized edits, such as pressing deeper, shifting an arm joint within a time window, or transplanting the best repetition of a bar. Coding agents propose a change, play it on the robot, and decide from the errors whether to keep it (Appendix~\ref{app:baseline}). This baseline optimizes $\Ereal$ directly and never suffers a sim-to-real gap. It first brought the Canon from 129 errors, in its first complete run, to a version with 48. We compare the two methods \emph{from this common version}: the baseline continues with further edits on the robot, and \method{} with the loop of Section~\ref{sec:method}. For the baseline, we count the versions that its own agents adopted, by a rule that also tolerates small setbacks.

\begin{figure}[t]
\centering
\begin{tikzpicture}
\begin{axis}[
  width=\linewidth,height=5.6cm,
  xmin=-19,xmax=23.2,ymin=0,ymax=106,
  xtick={-18,-12,-6,0,6,12,18,22},xticklabels={$-18$,$-12$,$-6$,0,6,12,18,22},
  ytick={0,20,40,60,80,100},
  xlabel={Versions played, counted from the common version},ylabel={Errors},
  label style={font=\footnotesize},tick label style={font=\scriptsize},
  grid=major,grid style={black!8},
  legend style={font=\scriptsize,at={(0.5,1.04)},anchor=south,legend columns=4,draw=black!30}]
\draw[black!45,dashed] (axis cs:0,0)--(axis cs:0,106);
\addplot[basec,semithick,mark=square*,mark size=1.6pt,mark options={fill=white,semithick}] coordinates
 {(-18,98)(-17,84)(-16,78)(-15,79)(-14,69)(-13,66)(-12,64)(-11,66)(-10,62)(-9,59)(-8,55)(-7,57)(-6,62)(-5,48)(-4,49)(-3,48)(-2,54)(-1,46)(0,48)(1,48)(2,54)(3,49)(4,46)(5,52)(6,49)(7,49)(8,44)(9,46)(10,50)(11,44)(12,47)(13,47)(14,44)(15,45)(16,44)(17,45)(18,44)(19,47)(20,42)(21,38)(22,39)};
\addlegendentry{baseline, rejected}
\addplot[only marks,basec,mark=square*,mark size=1.8pt] coordinates
 {(-18,98)(-17,84)(-16,78)(-14,69)(-13,66)(-12,64)(-10,62)(-9,59)(-7,57)(-5,48)(-1,46)(0,48)(8,44)(11,44)(14,44)(16,44)(19,47)(21,38)};
\addlegendentry{baseline, adopted by its agents}
\addplot[realc,semithick,mark=*,mark size=1.7pt,mark options={fill=white,semithick}] coordinates
 {(0,48)(1,50)(2,49)(3,51)(4,79)(5,62)(6,57)(7,64)(8,52)(9,48)(10,55)(11,64)(12,52)(13,60)(14,34)(15,31)(16,44)(17,41)(18,36)(19,37)(20,33)(21,35)(22,38)};
\addlegendentry{\method{}, rejected}
\addplot[only marks,realc,mark=*,mark size=1.9pt] coordinates {(0,48)(14,34)(15,31)};
\addlegendentry{\method{}, accepted}
\node[font=\scriptsize,text=black!70,anchor=north east] at (axis cs:-0.3,30) {common version: 48 errors};
\node[font=\scriptsize,text=black!70,anchor=north] at (axis cs:12.2,28) {\method{}: 31, later 0 (Figure~\ref{fig:main}a)};
\draw[black!45,very thin] (axis cs:21,35.5)--(axis cs:21,19);
\node[font=\scriptsize,text=black!70,anchor=north] at (axis cs:20.2,19) {baseline's best: 38};
\end{axis}
\end{tikzpicture}
\caption{\textbf{The Canon version by version, before and after the common version} (worst of the first three complete runs; linear scale). The baseline played 18 versions of its final phase before the common version and 22 after it, and all of them are shown. Of \method{}, the first 22 versions are shown. Filled markers are accepted versions, by each method's own rule. Three points rest on fewer than three runs (6 and 20 of the baseline, 13 of \method{}).}
\label{fig:versions}
\end{figure}
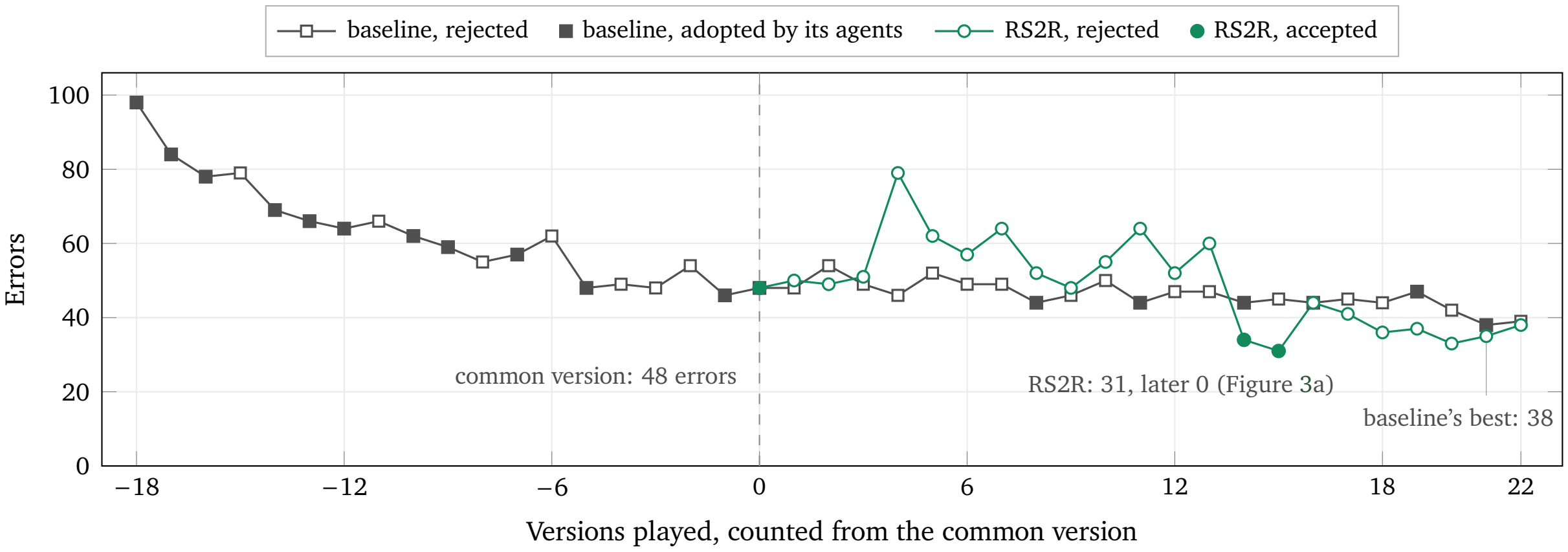

\para{Result.} Figure~\ref{fig:versions} shows the next 22 versions of each method, accepted or not. The baseline's progress was slowing down. Its errors had fallen from 98 to 48 over the 18 versions before the common one; over the next 22 they went from 48 to 38, with swings of up to 6 errors from one version to the next. It was ended there: the best version made 40 errors when it was replayed, and the version after it made 39. We therefore read 38 as the best result of the baseline and not as a proven limit of direct editing.

\method{} started worse: none of its first 13 versions beat the common one. The next two made 34 and 31 errors, and the loop then went on to zero (Figure~\ref{fig:main}a).

\para{Where the difference comes from.} The baseline and the last stage of \method{} use similar tools, namely local edits that are verified on the robot. In the baseline, such edits lowered the errors of the common Canon version only from 48 to 38. By the agents' own analysis, about 15 of the remaining errors came from the motion plan itself and needed coordinated changes of wrist and fingers. Safe RL in a calibrated simulator produced such changes and left a residue that local edits could finish. The first simulator of \method{} was fitted to logs of the baseline, so the comparison shows what each approach reaches from the common version, not the cost of learning the piece from scratch.

\section{Findings and Discussion}
\label{sec:findings}

The recursion works as long as the simulator can tell better trajectories from worse ones. We therefore ask how faithful it becomes, how far its predictions reach, and what remains once it stops helping.

\subsection{Does the simulator become more faithful?}
\label{sec:fidelity}

\finding{3}{Yes. Fitted to the trajectories that the robot plays, the simulator gets the number of errors and the ranking of versions about right. A partial calibration can be worse than none.}

\begin{table}[t]
\centering
\small
\caption{\textbf{Simulator fidelity}, with the trajectories held fixed: mean errors that the simulator predicts and, in parentheses, that the robot made. $\rho$: Spearman rank correlation between simulated and real errors. Part of the listed runs was used for fitting; on a second set of runs of the same 17 Canon versions, $\rho$ is 0.90. For Jingle Bells, each checkpoint is listed; 59 and 24 come from single runs.}
\label{tab:fidelity}
\begin{tabular}{@{}L{7.3cm}L{3.4cm}L{3.6cm}r@{}}
\toprule
Simulator & Evaluated on & Errors: sim.\ (real) & $\rho$\\
\midrule
Canon: assembled from URDFs & 15 runs & 163 (53) & 0.88\\
\hspace*{1em}+ keyboard pose, key release, arm error & same 15 runs & 95 (53) & $-0.30$\\
\hangindent=2em\hspace*{1em}+ fingertip pads, finger stiffness, arm response, key heights and triggers & 17 versions & 53 (51) & 0.93\\
\addlinespace
Turkish March: before a re-fit & 172 versions & 42 (37) & 0.30\\
\hangindent=2em\hspace*{1em}after it (arm response, finger tracking, key triggers, re-arm level) & same 172 versions & 29 (37) & 0.84\\
\addlinespace
Jingle Bells: fingertip pads, key triggers, arm drive & 3 RL checkpoints & 68, 26, 15 (59, 24, 17) & ---\\
\addlinespace
\hangindent=2em\emph{F\"ur Elise}: joint response, keyboard pose, key triggers, fitted to one run & same run; next version & \multicolumn{2}{L{4.6cm}@{}}{recalls 80 of 93 errors; 1 of 21}\\
\bottomrule
\end{tabular}
\end{table}

\para{The fit has to be complete.} The simulator assembled from URDFs ranked runs of the Canon well ($\rho=0.88$), but it predicted three times too many errors and almost the same number for every run: 157 to 171, where the robot made 35 to 84 (Table~\ref{tab:fidelity}). Correcting the keyboard pose, the key release and the arm error lowered the mean from 163 to 95 but destroyed the ranking ($\rho=-0.30$), a sign that the errors of the components had partly canceled each other. Only when fingertip pads, finger stiffness, arm response, key heights and triggers were fitted as well were both right, with 53 predicted for 51 real errors and $\rho=0.93$ over 17 versions.

\para{The fit has to be repeated.} On the Turkish March, the prediction was within 7 errors of the robot for 13 of the 15 accepted versions that made between 131 and 38 errors. When local corrections then lowered the real errors from 35 to 22 (iterations 20 to 23), the simulator still predicted 47 to 51. The next re-fit raised the rank correlation over 172 played versions from 0.30 to 0.84. This is why the simulation phase uses the trajectories that the robot is currently playing, and why it has to be repeated.

\subsection{Can it recognize the next improvement?}
\label{sec:recognize}

\finding{4}{Only near the trajectories it was fitted to, and only while errors are common. With few errors left, it can screen candidates, but the robot has to pick the best one.}

\para{Predictions are local.} On the Canon, the accepted policies made 4 to 34 errors on the robot but at most 5 in the simulator they were trained in (iterations 2 to 16), because RL had moved them to where the simulator was optimistic. The two versions that lowered the errors from 48 to 34 and 31 were hardly better than earlier ones in simulation. On \emph{F\"ur Elise}, the simulator fitted to one run recalled most errors of that run (80 of 93 and 18 of 21) but few of the next version's (1 of 21 and none of 5).

\para{Close to zero errors, the ranking is lost.} Even after the re-fit in Table~\ref{tab:fidelity}, the simulator predicted 19 or 20 errors for every accepted version of the Turkish March, from the one with 13 errors to the one with none, and among all versions with fewer than 30 real errors the rank correlation was only 0.35. On the Canon, the later simulator predicted 23 to 28 errors for the last three accepted versions, which made 3, 1 and none.

\subsection{What limits further policy improvement?}
\label{sec:limits}

\finding{5}{The simulator. Even the final one predicts 6 to 21 errors for trajectories that the robot plays without any, so RL stops helping before the last errors are gone. Corrections measured on the robot remove them.}

\para{The policy space saturates first.} Even after a last re-fit, later than the runs in Figure~\ref{fig:main}, the simulators predict 19, 21 and 6 errors for the final, error-free versions of the Canon, the Turkish March and Jingle Bells. Most of them are extra notes from light contacts with neighboring keys, which the real keyboard does not sound. RL cannot improve what such a simulator does not show. On the Turkish March, no RL checkpoint trained after iteration~18 improved on the best real trajectory, and the rest came from local corrections. Two notes, for example, had never sounded (the unbroken lines at 29 and 32\,s in Figure~\ref{fig:notes}b), because the right thumb sat 9\,mm in front of a black key while the wrist rose, and re-fingering the passage fixed them.

\para{Measurements help where the simulator is blind.} Two large drops on the Canon coincided with new reward targets that were measured on the robot, while the simulator stayed the same: to 34 errors after 13 versions with 48 to 79, and from 14 to 4 between iterations 12 and 16 (Section~\ref{sec:rl}). The last errors are millimeter-scale effects at single notes. Correcting them takes either a simulator that is accurate at that spot or a direct measurement on the robot. Closing this gap, so that the policy space can be used all the way down, is the main open problem.

\para{Open-loop deployment.} Our robot cannot sense the keys, so we deploy the policy's simulated rollout, as Virtuoso~\cite{rashid2026virtuoso} does. This suits a repeatable instrument and a fixed piece, but not tasks with real-world variation. Tactile or audio feedback would allow closed-loop execution.

\para{Per-piece fitting.} The most faithful simulators are fitted per piece, so a new piece needs its own recursion, and some fitted parameters compensate for unmodeled effects instead of measuring physics. Jingle Bells suggests that the cost is moderate when a piece can inherit an earlier simulator and network.

\para{Limits of this study.} Each piece followed one development path in which simulator, policy and reference changed together, so our attribution of gains is observational and not a controlled ablation. The baseline was ended while it was still improving slowly, so 38 errors are its best result and not a proven limit. Four pieces say little about arbitrary repertoire. The loop also relies on an instrument that resets and scores itself. Other tasks need the kind of automated reset and verification that ENPIRE~\cite{xiao2026enpire} constructs.

\section{Related Work}
\label{sec:related}

\para{Sim-to-real RL and real-robot RL.} Domain randomization~\cite{tobin2017dr,peng2018dynrand,openai2020dexterous,akkaya2019rubik,mehta2019adr} trains policies for a distribution of simulators, system identification~\cite{tan2018minitaur,hwangbo2019actuator} narrows this distribution before training, and online adaptation~\cite{kumar2021rma} infers parameters during execution. Closer to us are methods that update the simulator from real data. They adapt the distribution of its parameters~\cite{chebotar2019simopt,ramos2019bayessim,muratore2021bayrn,ren2023adaptsim}, search for the parameters themselves~\cite{du2021autotuned,memmel2024asid,lim2022real2sim2real}, learn corrections to its dynamics~\cite{hanna2017gat,golemo2018neural,he2025asap}, or infer physical parameters and residual dynamics jointly~\cite{yu2025nfc}. Real-to-sim-to-real pipelines rebuild scenes from real observations~\cite{torne2024rialto,yu2026f4r,liu2026robouniverse}, recent agents calibrate simulators from physical interaction data~\cite{zhang2026cue,hu2026simex,cao2026narcissus,nie2026aoe}, and where the simulator mainly generates training data, the question becomes what to generate~\cite{mandlekar2023mimicgen,ma2026metagensim,yu2026coda}. RL can also run on the robot itself, from grasping~\cite{kalashnikov2018qtopt} and walking~\cite{smith2022walk,wu2022daydreamer} to dexterous manipulation~\cite{zhu2019dexterous}. Starting from an existing policy~\cite{johannink2019residual,ankile2025residual,xie2026handelbot}, human corrections~\cite{luo2024hilserl}, and learned resets and rewards~\cite{eysenbach2018leave,zhu2020ingredients,gupta2021resetfree} reduce the robot time that it needs. It has no sim-to-real gap, but it explores on the hardware. We explore in simulation instead, and spend the real rollouts on evaluation, simulator fitting and measured corrections. We have no experimental comparison with real-robot RL; our baseline that learns on the robot is code as policy. Several of our components are known: residual policies~\cite{johannink2019residual,silver2018residual}, episodes that start along a reference motion~\cite{peng2018deepmimic}, and retargeting from human motion~\cite{handa2020dexpilot,qin2023anyteleop,qin2022dexmv}, also in combination with residual learning~\cite{li2025maniptrans}. What we add is the recursion. \method{} keeps a single scene, re-fits interpretable physical parameters to data that include the rollouts of the current best real behavior, validates them by per-note outcomes, and starts the next round from that behavior. Iterative learning control~\cite{arimoto1984ilc} also refines a repeated trajectory from real errors; our local corrections can be read as such a scheme applied by an agent, one note at a time.

\para{Safe RL and safe control.} Safe RL~\cite{garcia2015safe} is commonly formalized as a constrained Markov decision process: the policy maximizes its return while the expected cumulative cost stays below a limit~\cite{altman1999cmdp}. After early work on control under a risk limit~\cite{geibel2005risk}, deep RL methods enforced such limits with trust regions~\cite{achiam2017cpo}, Lyapunov functions~\cite{chow2018lyapunov}, Lagrange multipliers~\cite{tessler2019rcpo,ray2019benchmarking,stooke2020pid} and variational inference~\cite{liu2022cvpo}; later work adds robustness to perturbed observations~\cite{liu2023benign} and offline datasets and benchmarks~\cite{liu2024dsrl}. Safe control instead keeps the state inside a forward-invariant safe set at every time step. Barrier certificates prove that a system never reaches an unsafe set~\cite{prajna2004barrier}; safety indices~\cite{liu2014safeset,wei2019energy} and control barrier functions (CBFs)~\cite{wieland2007cbf,ames2014cbf,ames2017cbf,ames2019cbf} enforce this online, where a safety filter~\cite{hsu2024filter} projects the nominal control onto the safe controls. Extensions cover high relative degree~\cite{nguyen2016ecbf,xiao2019hocbf}, discrete time~\cite{agrawal2017dcbf}, multi-robot systems~\cite{wang2017barrier}, disturbances~\cite{jankovic2018robust} and learned dynamics~\cite{taylor2020learning,wei2022nndm,hu2024bond}. Barrier functions can be learned~\cite{robey2020cbf,liu2022ncbf,dawson2023certificates}; learned barrier functions, reachability value functions~\cite{bansal2017hj} and Q-filters can be verified~\cite{hu2024ncbf,yang2025hj,li2025qfilter}, and task-space plans can be certified against joint limits~\cite{hu2026verified}. State-wise safe RL~\cite{zhao2023statewise} brings the constraint on every time step into RL. One group corrects the actions of the policy while it learns, with a safety layer~\cite{dalal2018safe}, a shield~\cite{alshiekh2018shielding}, a model-free safe set algorithm~\cite{zhao2021issa} or a CBF~\cite{cheng2019cbfrl,ohnishi2019barrier,emam2025rcbf}; conversely, RL can learn the model error of a CBF controller~\cite{choi2020rlcbf}. Another group builds the limit into the policy optimization, through state-wise multipliers~\cite{ma2021fac}, Hamilton-Jacobi reachability~\cite{fisac2019bridging,yu2022rcrl}, neural barrier certificates~\cite{yang2023nbc} or the maximum cost along a trajectory~\cite{zhao2024scpo,zhao2024ascpo}. On humanoids, CBF-RL~\cite{yang2026cbfrl} filters actions in training so that no filter is needed at run time, and SuperSafe~\cite{teng2026supersafe} learns a tracking policy together with a candidate safe set. These approaches offer different levels of guarantee~\cite{brunke2022safe}. Our policy phase uses the Lagrangian method of safe RL as given. It differs from safe control in three ways: it limits the average cost and not every time step; it acts during training and not as an online filter; and it needs only costs that the simulator can evaluate, whereas a filter typically needs a safe set and a model of how commands change the state, which are hard to write down for contacts, motor currents and following errors. Particular to our setting are the origin of the costs and the simulator that evaluates them: stops of the real robot and failed checks become new costs, and the simulator is itself re-fitted to the robot. A limit that holds in simulation may still be violated on the robot. Every trajectory therefore passes the gates of Section~\ref{sec:spaces} before it is played, and a guard stops the motion when a measured limit is exceeded.

\begin{table}[t]
\centering\small
\caption{\textbf{Virtuoso~\cite{rashid2026virtuoso} and \method{} compared}, as described on the Virtuoso project page and in this report.}
\label{tab:virtuoso}
\begin{tabular}{@{}L{2.9cm}L{6.1cm}L{6.3cm}@{}}
\toprule
 & Virtuoso & \method{}\\
\midrule
Task input & scores with fingering & multi-view human video and MIDI\\
Policy & one general policy, fine-tuned per piece & a residual policy per piece, restarted from the best real trajectory\\
Policy optimization & gradients through a learned differentiable world model & safe RL with PPO in a physics simulator\\
Sim-to-real gap & closed once: keyboard pose by pressing keys, arm feedforward fitted on the real arm & closed repeatedly: simulator re-fits, re-anchoring, local corrections\\
Deployment & simulated rollout, open loop & simulated rollout, open loop\\
Reported results & note F1 in simulation; real recordings of 14 pieces & real errors per run on four pieces\\
\bottomrule
\end{tabular}
\end{table}

\para{Agentic robotics and robot piano playing.} Code as Policies~\cite{liang2023cap} and its successors~\cite{singh2023progprompt,huang2023voxposer} cast robot control as program synthesis by language models. Recent systems close the loop with execution feedback: ASPIRE~\cite{lu2026aspire} evolves control programs and accumulates a skill library, ENPIRE~\cite{xiao2026enpire} automates reset, verification and policy improvement so that agents can experiment on real robots, Cl\'eo~\cite{zhang2026cleo} argues for agents that build the simulator, data and policy and then step out of the control loop, and SEAR~\cite{wang2026sear} studies code-as-policy, agent-as-policy and VLA auto-research. Language models also write rewards and randomization ranges~\cite{ma2024eureka,ma2024dreureka}, reconstruct scenes from real demonstrations to generate training data~\cite{zhang2026agenticrsr}, combine world construction with policy development~\cite{gu2026real2worlds2real}, or act as the controller themselves~\cite{tang2026pear,li2026neso,li2026aurorua}. In our system, agents write the code, run the experiments and correct the loop, but no language model is in the control loop: what plays the piano is a fixed trajectory. Our baseline applies code as policies directly to hardware. On the task itself, RoboPianist~\cite{zakka2023robopianist} established piano playing as a benchmark for dexterous RL in simulation. Other work in simulation studies touch~\cite{xu2022piano}, human demonstrations and larger motion datasets~\cite{qian2024pianomime,zhao2024rp1m,wang2024furelise}, generalist policies~\cite{chen2025omnipianist}, and robustness and safety tasks~\cite{xu2026omnipiano}. On hardware, Zeulner et al.~\cite{zeulner2025piano} alternate simulated training, deployment and simulator updates; HandelBot~\cite{xie2026handelbot} adapts simulation-trained bimanual policies by finger alignment and residual RL on the robot; GAP~\cite{chen2026gap} learns an adaptation prior that uses feedback from repeated executions; PyRUA-Dex~\cite{ruan2026pyruadex} develops programmatic policies with coding agents, including bimanual piano demonstrations; and Expressive Robotic Pianist~\cite{liang2026expressive} adds control of key velocity for musical dynamics. Virtuoso~\cite{rashid2026virtuoso} is the closest system in how it deploys and the most different in how it learns (Table~\ref{tab:virtuoso}). It trains one general policy over 133 pieces by back-propagating through a differentiable world model of a RoboPianist simulator, following SuperMimic~\cite{liao2026supermimic}, and closes the sim-to-real gap once, by calibration and low-level control before deployment; we close it repeatedly. The two are complementary: a faster policy learner would shorten our policy phase, and run-by-run fitting could address errors that remain after calibration. Its project page reports no per-run error counts on the robot, so we make no numerical comparison. Neither physical bimanual piano playing nor alternating between simulation and hardware is new in itself. Our focus is the recursion itself: restarting from the best real trajectory, calibrating the simulator on per-note outcomes, and accounting for which part of the loop produced which gain.

\section{Conclusion}

We presented recursive sim-to-real, a loop that learns the simulator alongside the policy. Policy parameters are trained by safe RL in simulation and judged on the robot; simulation parameters are fitted to what the robot did with the trajectories it played; and the best of those trajectories is the next starting point. On a bimanual dexterous robot that learns piano pieces from human video, the loop took four pieces from tens or hundreds of wrong notes per run to none, and on the Canon it went far below the 38 errors that direct editing reached from the same trajectory. The analysis suggests a division of labor for self-improving robots: use the simulation space to make the simulator right where the robot currently is, the policy space for coordinated changes that are too large for local edits, and real measurements for the last millimeters. We expect the same recursion to apply wherever a robot can evaluate itself cheaply.

\clearpage
\appendix
\section*{Appendix}
\addcontentsline{toc}{section}{Appendix}

\noindent Appendices~\ref{app:frontend}--\ref{app:metrics} describe the implementation used for the Canon, the Turkish March and Jingle Bells; Appendix~\ref{app:displace} reports the recovery from a moved keyboard, Appendix~\ref{app:elise} describes the second implementation, and Appendix~\ref{app:negative} lists alternatives that did not help.

\section{Front End}
\label{app:frontend}

\para{Demonstrations.} The Canon was recorded with one RGB-D and four RGB cameras at 60\,fps, the Turkish March with six head-mounted and four static cameras at 30\,fps, and Jingle Bells with a head-mounted camera rig and four static cameras at 30\,fps. The keyboard's MIDI gives the notes of the last two. The notes of the Canon come from an audio transcription~\cite{kong2021transcription}, from which harmonic ghosts and notes without a nearby fingertip were removed (271 of 285 kept).

\para{Tracking and fingering.} The internal hand tracking model is trained on recordings from the same cameras; on the Canon, a key-press term also asks the finger that plays a note to be on its key. Only the 3D joint positions are used downstream. A rigid transform from the camera frame to the keyboard is fitted so that fingertips lie on their keys at note onsets, alternating with the assignment of notes to fingers by Hungarian matching on the distance between fingertip and key.

\para{Arm stage.} Targets for the robot's hand roots follow the human palm frames. A learned RL pose controller (100\,Hz policy, 400\,Hz safety shield) solves bimanual inverse kinematics along the piece under joint speed limits.

\para{Hand stage.} With the arms fixed, a small temporal network is fitted to the 40 finger joints and the trajectory is then refined directly. The objective rewards pressing each assigned key to a target depth (on white keys at first 9\,mm, later 12\,mm; less on black keys) behind its front edge, clearance of idle fingers and separation between fingers, and keeps the pose close to the human's. The result is limited in joint speed and acceleration, for the later pieces also low-pass filtered at 8\,Hz, and screened for collisions against the CAD model.

\section{Simulator}
\label{app:sim}

\para{Implementation.} We started in Isaac Lab with PhysX at 240\,Hz and later moved to MuJoCo with the MuJoCo-Warp backend at 2{,}400\,Hz, keeping the scene and the URDFs. After the move, one round of parameter fitting brought the new simulator to the ranking quality of the old one.

\para{Data for fitting.} Each run provides the keyboard's MIDI, arm feedback at 500\,Hz, and finger positions and currents at about 100\,Hz. Probe motions add slow and fast presses of single keys at several positions, repeated notes, and steps and chirps of the arms. When the robot plays the same trajectory twice, 93--98\% of the notes have the same outcome, which is the ceiling for any simulator.

\para{Measured values.} The arms lag their commands by 24--40\,ms and sag by 2.4--5.3\,mm at the fingertip. White keys sound at $3.15^\circ$, or 8.0\,mm at their front edge, and a fast repeat sounds only after the key has returned far enough, which we model with a re-arm level. Arm motion is modeled by a multi-joint response fitted to logged runs (held-out $R^2$ of 0.85--0.94).

\para{Rejected changes.} Many plausible changes failed the acceptance test of Section~\ref{sec:simphase}, among them softer fingers from a static measurement, keys with chamfered edges, a trigger that depends on key velocity, and a more accurate arm model. The common reason is compensation: a more accurate component can make the whole less accurate until its partner errors are fixed as well.

\section{Safe Reinforcement Learning}
\label{app:rl}

\begin{table}[ht]
\centering\small
\caption{Policy, environment and PPO settings.}
\label{tab:hparams}
\begin{tabular}{@{}L{3.6cm}L{12.0cm}@{}}
\toprule
Setting & Value\\
\midrule
Actor and critic & MLP $[1024,512,256,128]$, ELU, same 652-d observation\\
Observation & joint error (54), joint velocity (54), reference (54) and its change at $+1$, $+3$, $+6$ frames (162), fingertip positions (30), key angles relative to the trigger (61), key-on targets at $+1$, $+3$, $+6$ frames (183), previous action (54)\\
Action & residual on 54 joints, scale 0.12\,rad (arms) and 0.45\,rad (fingers), low-pass filtered, then speed and acceleration limits\\
Rates and episodes & policy 60\,Hz, commands 240\,Hz; 5-s episodes from random frames of the piece\\
Samples & 1{,}024 environments, 24 steps per iteration; typically 1{,}000 iterations per round with a checkpoint every 125, and only 125--250 iterations in the last Canon rounds\\
PPO & learning rate $3\times10^{-4}$ for new and $1\times10^{-4}$ for resumed policies, adaptive (target KL 0.01); $\gamma=0.99$, GAE $\lambda=0.95$; clip 0.2; entropy 0.002; 5 epochs, 4 minibatches\\
Exploration noise & initial standard deviation 0.15--0.2, reset when the reference changes\\
\bottomrule
\end{tabular}
\end{table}

\para{Reward terms.} Main terms and weights: tracking of hands (1.0) and arms (0.5), key hit (2), onset (2), missed note ($-10$ to $-40$), extra onset ($-10$ to $-30$), key pushed beyond 30\% of its trigger outside a note ($-5$), late release ($-3$), and shaping of fingertip depth, lateral position and clearance to neighboring keys (0.5--1 per mm). Regularizers penalize action size and rate, finger current, penetration, and excess arm speed.

\para{Constraints.} Multipliers are updated with step 0.5 and clipped to at least 0.05 and at most 10, or 30 for the most important costs. Constraints added after a stop of the robot or a failed check include following-error limits per joint class (after stops caused by the abduction joint of a finger), a limit on the arm's combined wrist angles (the controller had clamped its command, and a thumb stayed in the key bed), an arm acceleration limit at the level measured on the real arm, clearance for links other than the fingers (a camera mount came within 0.5\,mm of the piano in the collision check), a band around a key's front edge that the thumb must avoid (a caught thumb), and speed limits for idle fingers (an idle little finger had curled into a key and jammed). Limits far below what the starting policy achieves drive the multipliers to their caps and swamp the note reward, so we set them near the starting level.

\para{Domain randomization.} Training randomizes key trigger depth (up to 25\% deeper), keyboard position (2--3\,mm), arm timing ($\pm30$\,ms), and the stiffness and damping of arms, fingers and keys (10--30\%). Evaluation and export use the nominal simulator.

\para{Windowed repair.} In the variant used for the last Canon rounds, a blend of earlier policies is frozen as the base. The trainable policy adds to it only through a per-joint weight that ramps to one within 0.1\,s in short windows around the notes that the robot still got wrong and is zero elsewhere.

\section{Evaluation Protocol and Safety}
\label{app:scoring}

\para{Scoring.} Played and reference notes of the same pitch are matched by an optimal one-to-one assignment within a half-window of $\min(150\,\mathrm{ms},\,0.45\,g)$, where $g$ is the gap to the nearest note of the same pitch and hand. Errors are the unmatched reference notes plus the unmatched played notes. Up to iteration~16, the Canon scorer ignores unmatched notes next to labels that were removed from the transcription. Runs stopped by a guard are used for fitting but not for scoring.

\para{Accepted iterations.} The worst of the first three complete runs of a version decides whether it is accepted; the first version of the Turkish March has a single run. Other versions with fewer than three complete runs are not counted as accepted. We use the worst run and not the mean because it is a count that the robot actually produced, and because it is zero only if all three runs are error-free. Versions differ if their joint trajectories differ. About two versions were played per accepted one on Jingle Bells, three for the baseline (by its own rule, Appendix~\ref{app:baseline}), and seven to eight on the Canon and the Turkish March. The standard deviation between runs of the same trajectory is typically one error for \method{} and three for the baseline.

\para{Safety and unattended operation.} Before a run, the whole trajectory is screened against the CAD models and the joint limits. During a run, guards on following error, current, temperature and stale telemetry stop the motion and trigger a scripted lift-first withdrawal. Scripts also clear servo faults and restart the controller after a freeze.

\section{Code-as-Policy Baseline}
\label{app:baseline}

The baseline plays the same Canon excerpt with the same scorer. Its policy is an open-loop trajectory program derived from the retargeted demonstration. Agents in four roles (planner, policy writer, verifier, reflection) modify it through bounded scripts, each confined to a smooth time window: press offsets, pad lifts, bumps on finger and arm joints, transplants of the best repetition of a bar, landing corrections by iterative learning control, and re-planned segments. The earlier phases were run partly by OpenAI Codex, the final phase by Claude Opus~5.5.

\para{Acceptance.} In the final phase, each version was played in a block of three runs. The agents' rule accepts a version if its mean number of errors is clearly lower than that of the best version, or slightly lower while the number of recurring errors (those in at least two of the three runs) also falls, and if at least 95\% of a set of protected notes still sound. Versions that add safety margin may raise the errors by at most one. The planner could override the rule and did so several times, also for the best version. The errors of the adopted versions therefore do not fall at every step.

\para{Final phase.} The finger gains were lowered before this phase, which raised the errors of the same trajectory, so errors are not strictly comparable across phases. The final phase started with a version that made 98 errors. It played 41 versions, of which the agents adopted 18 (Figure~\ref{fig:versions}). The common version of Section~\ref{sec:comparison} is the 19th version of this phase. It made 42, 40 and 48 errors in its first three runs, and 43 to 57 in twelve later runs that were played as controls during the work on \method{}.

\para{Best version.} The best version, the 40th, made 36, 37 and 38 errors, and 40 when it was replayed later. In its first three runs, 36 errors recurred at least twice, so its errors were almost all systematic. The next version made 38, 39 and 35 errors and was not adopted. The one after it was stopped by a hardware fault in its first run, and the baseline was ended there. The agents attributed about 15 errors per run to the motion plan itself: the commanded wrist is too far from the key when the note is due, and edits that would bring it there exceed the speed limit of the arm.

\section{Note-Length and Hand-Shape Metrics}
\label{app:metrics}

\para{Note length.} Durations are MIDI key-down to key-up of the matched note; a missed note counts as an error of 1. The reference is the recorded MIDI or, for the Canon, the transcription. The mean is taken over notes of at least 0.25\,s (206 on the Canon, 25 on the Turkish March, 29 on Jingle Bells) and then over at least three complete runs.

\para{Idle anomaly.} A finger is idle when it owns no note from 0.25\,s before an onset to 0.15\,s after an offset. Its position is computed from the measured joints at 20\,Hz. An idle frame is anomalous if the fingertip is more than 40\,mm (or the pianist's 90th percentile, if larger) above the white keys, less than 3\,mm above the key below, or more than half a key to the side of its home position, if the finger is raised and nearly straight (claw), or if its flexion differs from the pianist's by more than $30^\circ$; for the thumb, only the two height criteria apply. The home position is the finger's median sideways position relative to its knuckle while it presses. It is taken from one early version of each piece and kept for all others, because longer holds would shift it. The metric is a heuristic and not a human rating.

\section{Recovering from a Moved Keyboard}
\label{app:displace}

The keyboard was later moved and put back by hand. Jingle Bells was unaffected, but the previously error-free versions of the Canon and the Turkish March made 4 and 11 errors. The per-note analysis showed left-hand notes landing on the lower neighbor and right-hand fingers on the front edges of keys, and finger-only corrections restored error-free playing in 3 and 2 accepted iterations, counted from the first version on the moved keyboard. A fit to the robot's own presses then placed the keys 0.9\,mm higher than before, and the simulator was updated.

\section{Second Implementation: \emph{F\"ur Elise}}
\label{app:elise}

\para{Recording and agents.} The input is one performance of 292 notes recorded by a 4K camera, four static and two head-mounted cameras, and the keyboard's MIDI. OpenAI Codex with GPT-6.3-Astra worked in two lead sessions, one for the reconstruction of hands and keyboard and one for retargeting, simulation, learning and the robot runs. The software had first been exercised on an earlier recording of the piece, whose runs are not counted.

\para{Versions.} The first version is the retargeted trajectory after adjustments of press depth and timing, a joint solve of arms and hands where the hands overlap, and 28 fingertip edits, all checked only in simulation. An edit moves one fingertip in the keyboard frame within a short window with smooth ramps and is compiled into finger-joint commands by inverse kinematics. All edits were computed offline and checked in simulation before the next test. Table~\ref{tab:eliseladder} lists the five tests. The photo in Figure~\ref{fig:teaser} is a frame of the published performance~\cite{persim2026blog}, with the background lightened so that the black gloves can be seen.

\para{Simulator fitted to a run.} The deviation of the measured from the commanded joints is explained by a delay per arm and hand, a gain and bias per joint, and a local residual that fades as a new command departs from the played one. Contact is fitted through an equivalent keyboard pose and one press and one release angle per key. The simulator fitted to T01 predicted 102 errors and recalled 80 of the 93 real ones; applied to the next version, it recalled 1 of 21. The simulator fitted to T02 predicted 28 and recalled 18 of 21; applied to the next version, it recalled none of 5.

\para{Policy.} For a window of wrong notes, a Gaussian policy outputs four bounded coefficients per edit: a fingertip offset of up to 4, 3 and 5\,mm along the three keyboard axes and a time shift of up to 42\,ms. It is trained by a few steps of clipped PPO with mirrored samples in the fitted simulator, and a sample is adopted only if it also passes the simulator that was not fitted to the run.

\begin{table}[ht]
\centering\small
\caption{\emph{F\"ur Elise}: the five real-robot tests, one complete run each. The test names are those of the announcement~\cite{persim2026blog}.}
\label{tab:eliseladder}
\begin{tabular}{@{}lL{7.4cm}rrrr@{}}
\toprule
Test & Version & Missed & Extra & Errors & Note-length error\\
\midrule
T01 & retargeted reference & 23 & 70 & 93 & 0.199\\
T02 & 10 edits from RL and 150 local edits & 7 & 14 & 21 & 0.145\\
T03 & 29 local edits & 1 & 4 & 5 & 0.115\\
T04 & 27 local edits & 0 & 1 & 1 & 0.098\\
T05 & one local edit & 0 & 0 & \textbf{0} & 0.098\\
\bottomrule
\end{tabular}
\end{table}

\section{Alternatives That Did Not Help}
\label{app:negative}

\emph{Domain randomization in place of calibration.} An early Canon policy trained with a randomized keyboard pose was stopped by a guard at the same note in all three of its runs, and up to that note it made more errors than the policy that it was trained from. \emph{A learned world model as the training environment.} RL inside it raised the reward while adding wrong notes, because the model mispredicted error counts for commands away from its training data; Virtuoso~\cite{rashid2026virtuoso} avoids this by training its model on the current policy's rollouts. \emph{One simulator and one policy for all pieces.} Key triggers fitted on some pieces failed on others, and a shared policy left the Turkish March at 234 errors. \emph{Blanket trajectory rules.} A minimum press depth for the whole piece made off-center fingertips slide sideways and added errors, whereas edits at the notes that were wrong did not.

\end{document}

%% file: figures/teaser.tex
\begin{tikzpicture}[x=1pt,y=1pt,font=\sffamily,inner sep=0pt,outer sep=0pt,
  handoff/.style={font=\sffamily\bfseries\fontsize{10}{11}\selectfont},
  lane/.style={handoff},
  legendword/.style={anchor=west,font=\sffamily\bfseries\fontsize{8}{9}\selectfont},
  act/.style={font=\sffamily\bfseries\fontsize{9.25}{10}\selectfont},
  go/.style={line width=2.2pt,-{Stealth[length=6.9pt,width=6.4pt]}},
  tag/.style={text=basec,font=\sffamily\bfseries\fontsize{8.5}{9}\selectfont},
  next/.style={line width=1.5pt,line cap=butt,dash pattern=on 4.2pt off 2.6pt,-{Stealth[length=5.6pt,width=5.6pt]}}]
\path[use as bounding box] (0,0) rectangle (\linewidth,168pt);
\colorlet{feedback}{realc!74!black}
\colorlet{simink}{simc!88!black}
\begin{scope}[line cap=round,line join=round]
\foreach \x in {42,216}
  \fill[Taupe!17,rounded corners=2.5pt] (\x-40,140.8) rectangle ++(80,11.6);
\node[anchor=base,font=\sffamily\bfseries\fontsize{14}{15}\selectfont,text=Ink] at (129,157.2) {\textcolor{simink}{Simulation} and \textcolor{polc}{policy} co-evolve};
\node[tag] at (42,146.6) {Current round};
\node[tag] at (216,146.6) {Next round};
\def\rsMonitor#1#2#3#4{
  \begin{scope}[shift={(#1,115)}]
    \ifnum#4=1 \colorlet{simc}{simc!88}\fi
    \path[fill=simc!25,draw=simc,line width=1pt] (-5,-17)--(-7,-23)--(7,-23)--(5,-17)--cycle;
    \draw[simc,line width=1.5pt] (-15,-23)--(15,-23);
    \draw[draw=simc,fill=white,line width=1.55pt,rounded corners=3pt] (-40,-17) rectangle (40,23);
    \foreach \x in {-30,-20,...,30} \draw[simc!14,line width=.45pt] (\x,-15)--(\x,11);
    \foreach \y in {-11,-5,1,7} \draw[simc!14,line width=.45pt] (-38,\y)--(38,\y);
    \draw[simc,line width=1.95pt] (-36,6.4)--(#2-7,6.4) .. controls (#2,6.4) and (#2-5,#3) .. (#2+3,#3)
          --(#2+18,#3) .. controls (#2+25,#3) and (#2+21,6.4) .. (#2+29,6.4)--(36,6.4);
    \draw[feedback,dash pattern=on 2.7pt off 1.9pt,line width=1.4pt] (-36,8)--(-12,8)
         .. controls (-5,8) and (-10,-12) .. (-2,-12)--(13,-12) .. controls (20,-12) and (16,8) .. (24,8)--(36,8);
    \ifnum#4=1
      \draw[simc,line width=1.45pt] (-37,16.7)--(-32.5,16.7);
      \node[legendword,simink] at (-30.5,16.7) {Simulated};
      \draw[feedback,line width=1.35pt,dash pattern=on 2.15pt off 1.55pt] (8.55,16.7)--(13.9,16.7);
      \node[legendword,feedback] at (15.8,16.7) {Robot};
    \else
      \foreach \x/\p in {-25/-4,0/5,25/-1}{
        \draw[simc!37,line width=1.5pt] (\x-9,16.7)--(\x+9,16.7);
        \draw[simc,line width=1.5pt] (\x-9,16.7)--(\x+\p,16.7);
        \draw[simc,fill=white,line width=1pt] (\x+\p,16.7) circle (2.25);}
    \fi
  \end{scope}}
\def\rsPolicy#1#2#3{
  \begin{scope}[shift={(#1,39.5)}]
    \ifnum#1=42 \colorlet{polc}{polc!85}\fi
    \draw[polc,fill=polc!4,rounded corners=4pt,line width=1.45pt] (-40,-37) rectangle (40,14);
    \begin{scope}[shift={(-10,0)}]
      \foreach \i in {-7,0,7} \foreach \j in {-9,-3,3,9}
        \draw[polc!38,line width=.65pt] (-18,\i)--(0,\j);
      \foreach \i in {-5,5} \foreach \j in {-9,-3,3,9}
        \draw[polc!38,line width=.65pt] (0,\j)--(18,\i);
      \draw[polc,line width=1.45pt] #2;
      \foreach \i in {-7,0,7} \draw[polc,fill=white,line width=1pt] (-18,\i) circle (2.1);
      \foreach \i in {-9,-3,3,9} \fill[polc] (0,\i) circle (2.15);
      \foreach \i in {-5,5} \draw[polc,fill=white,line width=1pt] (18,\i) circle (2.1);
    \end{scope}
    \begin{scope}[shift={(-37,-34)}]
      \fill[white] (0,0) rectangle (74,20);
      \foreach \i in {0,...,4} \draw[Ink,fill=white,line width=.45pt] (0,4*\i) rectangle ++(8,4);
      \foreach \i in {1,3,4} \fill[Ink] (0,4*\i-1) rectangle ++(4.8,2);
      \foreach \i in {0,...,5} \draw[polc!22,line width=.4pt] (8.3,4*\i)--(74,4*\i);
      \foreach \i in {1,...,9} \draw[polc!17,line width=.4pt] (9+7.2*\i,0)--++(0,20);
      \foreach \i/\y in {0/18,1/16,2/18,3/16,4/18,5/6,6/14,7/10,8/2}
        \draw[draw=WarmGrey,fill=white,rounded corners=.65pt,line width=.7pt] (9.6+7.2*\i,\y-1.4) rectangle ++(5.9,2.8);
      \foreach \i/\y in {#3}
        \fill[polc,rounded corners=.75pt] (9.15+7.2*\i,\y-1.85) rectangle ++(6.8,3.7);
    \end{scope}
    \begin{scope}[shift={(25,0)},scale=.86]
      \path[fill=polc,draw=white,line width=1.1pt] (0,12) .. controls (3.4,9.4) and (6.6,8.6) .. (10,8.6)--(10,1) .. controls (10,-6) and (5,-10.2) .. (0,-12.6) .. controls (-5,-10.2) and (-10,-6) .. (-10,1)--(-10,8.6) .. controls (-6.6,8.6) and (-3.4,9.4) .. (0,12)--cycle;
      \draw[white,line width=2pt] (-4.6,-.4)--(-1.2,-4)--(5,3.6);
    \end{scope}
  \end{scope}}
\rsMonitor{42}{-20}{-1.2}{1}
\rsMonitor{216}{-5.65}{-10.1}{2}
\rsPolicy{42}{(-18,0)--(0,9)--(18,-5) (-18,-7)--(0,-3)--(18,5)}{0/18,2/18,3/16,5/6,7/10}
\rsPolicy{216}{(-18,7)--(0,-3)--(18,-5) (-18,0)--(0,3)--(18,5)}{0/18,1/16,2/18,3/16,4/18,5/6,6/14,7/10}
\foreach \y/\col in {116/simc,26/polc}
  \foreach \x in {261,265,269} \fill[\col!80] (\x,\y) circle (1.05);
\draw[realc!14,line width=.65pt,fill=realc!5] (129,76) circle (32);
\foreach \x in {42,216} \draw[go,polc] (\x,88)--(\x,57.5);
\node[act,polc] at (20,72.5) {Safe RL};
\node[act,polc] at (238,72.5) {Safe RL};
\node[lane,simink] at (129,128) {Simulation update};
\draw[next,simc] (89,117.5)--(169,117.5);
\node[lane,polc] at (129,33) {Policy iteration};
\draw[next,polc] (89,23.5)--(169,23.5);
\draw[WarmGrey,fill=white,rounded corners=.65pt,line width=.8pt] (92,9.2) rectangle ++(6.4,3.6);
\node[legendword,basec,anchor=base west] at (100.5,8.4) {Missed};
\fill[polc,rounded corners=.75pt] (132,9) rectangle ++(7,4);
\node[legendword,polc,anchor=base west] at (141,8.4) {Played};
\draw[go,polc,line width=2.35pt] (85.5,41.5) .. controls (95,44) and (96,54) .. (102,60);
\node[act,polc] at (77,64) {Play};
\draw[go,feedback,line width=2.35pt] (155,89) .. controls (163,93) and (164,101) .. (172.5,105);
\node[act,feedback] at (182,82) {Re-fit};
\begin{scope}[shift={(129,60)},scale=.5]
  \foreach \i in {0,...,7} \draw[draw=feedback,fill=white,line width=.6pt] (-40+10*\i,0) rectangle ++(10,18);
  \draw[feedback,fill=realc!55,line width=.65pt] (-10,-2.2) rectangle ++(10,20.2);
  \foreach \k in {-30,-20,0,10,20} \fill[Ink] (\k-2.7,7.5) rectangle (\k+2.7,18);
  \foreach \w/\c in {9pt/feedback,6.8pt/white} \draw[\c,line width=\w] (14,81)--(-2,65)--(2,50);
  \draw[feedback,fill=realc!12,line width=1pt] (14,81) circle (8);
  \fill[feedback] (14,81) circle (3.5);
  \draw[feedback,fill=realc!12,line width=1pt] (-2,65) circle (8);
  \fill[feedback] (-2,65) circle (3.5);
  \foreach \w/\c in {4.1pt/feedback,2.45pt/realc!60!black}
    \draw[\c,line width=\w] (-9.5,41)--(-20,31.5)--(-21.5,23.5)
      (-6.5,36)--(-8.5,24)--(-5.6,8) (-.3,35)--(2.5,29)--(5,22.8)
      (6,35.6)--(12.3,29.5)--(14.8,23.5) (10.5,39)--(21,31)--(24.5,24.5);
  \draw[feedback,fill=realc!60!black,line width=.8pt,rounded corners=2pt] (-12.5,39)--(-9.5,52)--(12,52)--(15.5,39)--(11,33)--(-7.5,33)--cycle;
  \draw[feedback,fill=realc!45,line width=.8pt,rounded corners=1pt] (-7,51) rectangle (10,56);
  \foreach \p in {(-20,31.5),(-8.5,24),(2.5,29),(12.3,29.5),(21,31),(-6.6,37),(-.4,36.2),(6.1,36.6),(11.2,39.2),(-9.8,41.6)} \fill[white] \p circle (1.5);
  \begin{scope}[shift={(-33,47)},rotate=10]
    \fill[feedback] (0,0) ellipse (4 and 3) (12,2) ellipse (4 and 3);
    \draw[feedback,line width=1.1pt] (3,0)--(3,14)--(15,16)--(15,2);
    \fill[feedback] (3,14)--(15,16)--(15,12)--(3,10)--cycle;
  \end{scope}
\end{scope}
\node[handoff,feedback] at (129,52.5) {Robot};
\end{scope}
\node[anchor=north east] at (\linewidth,168pt) {\includegraphics[width=190pt]{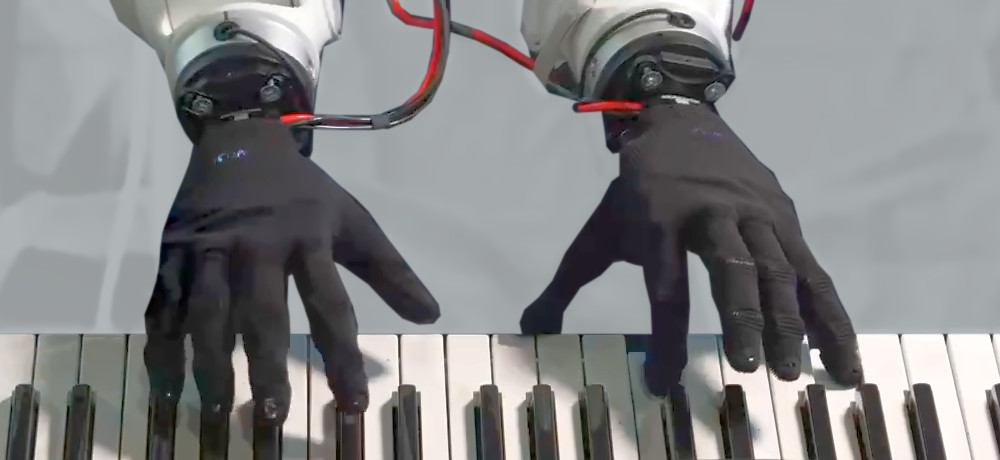}};
\node[anchor=base west,font=\sffamily\bfseries\fontsize{10.5}{11}\selectfont] at (280,68.25) {F\"ur Elise};
\node[anchor=base east,font=\sffamily\fontsize{9.5}{10}\selectfont] at (\linewidth,68.25pt) {Wrong notes per full run};
\begin{axis}[at={(298pt,12.3pt)},anchor=south west,width=171pt,height=38pt,scale only axis,
  xmin=.55,xmax=5.45,ymin=0,ymax=100,axis lines=none,clip=false,
  xtick=\empty,ytick=\empty]
  \node[font=\sffamily\footnotesize,text=WarmGrey,xshift=-8.5pt,yshift=7.3pt] at (axis cs:1,100) {\strut Retargeting};
  \node[font=\sffamily\footnotesize,text=WarmGrey,yshift=7.3pt,xshift=1.25pt] at (axis cs:2,100) {\strut RL + edits};
  \node[font=\sffamily\footnotesize,text=WarmGrey,yshift=7.3pt] at (axis cs:4,100) {\strut Trajectory edits};
  \pgfplotsinvokeforeach{1.5,2.5}{
    \draw[Taupe,dash pattern=on 1.55pt off 2pt,line width=.55pt] (axis cs:#1,0)--(axis cs:#1,100);}
  \pgfplotsinvokeforeach{0,50,100}{
    \draw[Taupe!62,line width=.35pt] (axis cs:.55,#1)--(axis cs:5.45,#1);
    \node[anchor=east,xshift=-4pt,text=WarmGrey,font=\sffamily\footnotesize] at (axis cs:.55,#1) {#1};}
  \addplot[feedback,line width=1.45pt,mark=*,mark size=2.9pt,
    mark options={draw=white,line width=.9pt,fill=feedback},
    point meta=y,
    nodes near coords={\pgfmathprintnumber[assume math mode=true]{\pgfplotspointmeta}},
    every node near coord/.append style={handoff,feedback,anchor=south,yshift=5pt},
    coordinate style/.condition={\coordindex==0}{xshift=-3pt,yshift=-18pt},
    coordinate style/.condition={\coordindex==1}{xshift=6.15pt,yshift=-2.6pt}]
    coordinates {(1,93) (2,21) (3,5) (4,1) (5,0)};
  \pgfplotsinvokeforeach{1,...,5}{
    \node[anchor=north,yshift=-5pt,font=\sffamily\footnotesize] at (axis cs:#1,0) {T0#1};}
\end{axis}
\end{tikzpicture}